\documentclass{article}

\usepackage{enumitem}
\usepackage{microtype}
\usepackage{multirow}
\usepackage{graphicx}
\usepackage{subfigure}
\usepackage{booktabs} 

\usepackage{hyperref}

\usepackage{xurl}
\usepackage{xspace}
\newcommand{\sys}{MixLoop\xspace}

\usepackage{amsmath}
\usepackage{amssymb}
\usepackage{amsthm}
\newtheorem{theorem}{Theorem}
\newtheorem{lemma}[theorem]{Lemma}
\newtheorem{assumption}[theorem]{Assumption}
\newtheorem{remark}[theorem]{Remark}
\newtheorem{corollary}[theorem]{Corollary}
\newtheorem{proposition}[theorem]{Proposition}

\usepackage[accepted]{mlsys2025}

\mlsystitlerunning{\sys: Mixed-Depth Serving of LoopLMs via Model–System Co-Design}

\begin{document}

\twocolumn[
\mlsystitle{\sys: Mixed-Depth Serving of Looped Language Models via Model–System Co-Design}



\mlsyssetsymbol{equal}{*}
\mlsyssetsymbol{intern}{$\dagger$}

\begin{mlsysauthorlist}
\mlsysauthor{Yongjun He}{eth,equal,intern}
\mlsysauthor{Boran Han}{amazon,equal}
\mlsysauthor{Annan Yu}{scot,equal}
\mlsysauthor{Yu Huang}{upenn,intern}
\mlsysauthor{Xiyuan Zhang}{amazon}
\mlsysauthor{Bernie Wang}{aws}
\mlsysauthor{Shuai Zhang}{amazon}
\end{mlsysauthorlist}

\mlsysaffiliation{eth}{ETH Z\"{u}rich}
\mlsysaffiliation{amazon}{Amazon AGI}
\mlsysaffiliation{scot}{Amazon SCOT}
\mlsysaffiliation{upenn}{University of Pennsylvania}
\mlsysaffiliation{aws}{AWS AI}

\mlsyscorrespondingauthor{Shuai Zhang}{shuaizs@amazon.com}


\vskip 0.3in

\begin{abstract}
Recurrent computation in latent space has emerged as an efficient and promising paradigm for solving complex and logic-intensive tasks.
Recent looped architectures realize this paradigm by recurrently applying the same stack of Transformer layers before generating each token, decoupling the amount of computation from the number of parameters. 
We observe that varying recurrence depth offers a range of accuracy–latency trade-offs, creating an opportunity to accommodate requests with diverse compute budgets.
Exploiting this flexibility requires improving both model quality at target recurrence depths and system efficiency when serving requests with heterogeneous compute budgets.

This paper presents \sys, a system for mixed-depth serving of looped language models (LoopLMs) that efficiently serves requests with heterogeneous, user-specified compute budgets.
At its core is a depth-specific low-rank adaptation scheme, which independently trains adapters for each target total recurrence depth on a shared recurrent backbone.
We co-design a serving system around this adaptation scheme, adopting loop-level scheduling and a new depth-aware memory-management design.
Our theoretical analysis establishes sufficient conditions for depth-specific adaptation to reduce cross-entropy at a fixed depth, accounting for approximation, optimization, and generalization errors.
Our evaluation shows that \sys achieves up to $2.36\times$ the throughput of prior approaches built on state-of-the-art serving systems, with lower latency when serving requests with heterogeneous compute budgets.
\end{abstract}

]



\printAffiliationsAndNotice{\mlsysEqualContribution \textsuperscript{$\dagger$}Work done during an internship at Amazon} 

\section{Introduction}
\begin{figure}[t]
\centering
\includegraphics[width=\columnwidth]{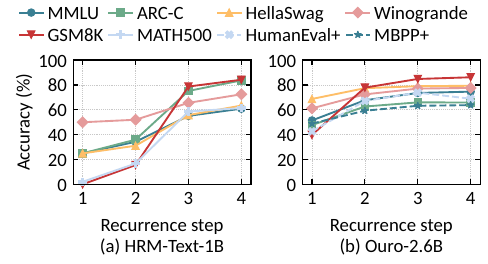}
\caption{
Accuracy across recurrence steps for the pretrained HRM-Text-1B~\cite{hrmtext} and Ouro-2.6B~\cite{ouro} models.
Both models can retain substantial accuracy at reduced depths, suggesting favorable accuracy–compute trade-offs.
}
\label{fig:intro_accuracy_depth}
\end{figure}

Large language model (LLM) services receive user requests that vary in task difficulty and come with different compute budgets~\cite{routellm, hybridllm, AutoMix, Aegaeon}.
For looped language models (LoopLMs)~\cite{ouro, hrmtext, huginn}, recurrence depth serves as a control knob for inference-time computation, determining how many times a stack of Transformer layers is applied before each token is generated.
We observe that these models can achieve strong accuracy at reduced recurrence depths (Figure~\ref{fig:intro_accuracy_depth}), exposing multiple accuracy–latency operating points on the same model~\cite{hrmtext, ouro}.
This flexibility allows a service to accommodate different compute budgets: latency-sensitive requests can run at shallower depths, while reasoning-intensive requests with larger budgets can run at deeper ones.
When a service handles such requests concurrently at different user-specified recurrence depths, we call this setting \emph{mixed-depth serving}.
We focus on request-level depth selection, in which each request runs at a single depth chosen by the user to match its compute budget.
\emph{High-performance mixed-depth serving with looped Transformers requires improving both model quality at target recurrence depths and system efficiency when serving requests with heterogeneous compute budgets.}

The model-side challenge is to improve quality at the targeted recurrence depths while limiting the memory overhead of serving multiple depth-specific models.
One option is to run the same pretrained model unchanged at different recurrence depths.
In this case, all depths share the same pretrained parameters.
However, the reduced-depth configurations are not individually optimized for their target depths~\cite{hrmtext, huginn}.
Another option is to adapt a separate full model for each target depth, which provides depth-specific optimization but requires maintaining multiple full models, each pretrained for a specific depth.
Neither approach is satisfactory: the former sacrifices depth-specific optimization, while the latter incurs substantial model-storage overhead~\cite{MuxServe}.

The system-side challenge is to efficiently serve requests with heterogeneous recurrence depths.
Requests require different numbers of recurrent steps before generating a token, so their token-generation boundaries often do not align.
The serving system must accommodate this variation while maintaining efficient batching~\cite{orca, llmstation}.
Memory demand also varies with depth: each recurrent step maintains a separate KV cache slot, so a request's cache footprint grows with both recurrence depth and sequence length.
Unnecessary KV reservation for shallower requests can limit concurrency and further reduce batching opportunities~\cite{vllm, jenga}.

To cope with the challenges described above, we present \sys, a mixed-depth serving system for looped language models that efficiently serves requests with heterogeneous, user-specified compute budgets.
We adopt a model–system co-design approach that combines a new depth-specific model adaptation scheme with serving-system optimizations.
On the model side, it uses depth-specific low-rank adaptation to specialize a shared recurrent backbone for different target depths with limited additional parameter overhead.
On the system side, it combines loop-level scheduling with a new depth-aware memory-management design that allocates KV-cache capacity according to each request’s recurrence depth.

We provide a theoretical analysis of depth-specific low-rank adaptation, establishing sufficient conditions for reducing language-modeling loss relative to the unadapted backbone at a fixed recurrence depth. 
Our comprehensive evaluation on NVIDIA L4 and H100 GPUs demonstrates that \sys achieves up to $2.36\times$ the offline throughput of baselines built on state-of-the-art serving systems, while reducing online latency.
Additional experiments show that depth-specific adaptation improves model quality at fixed recurrence depths and examine hidden-state compensation.

\begin{figure}[t]
\centering
\includegraphics[width=\columnwidth]{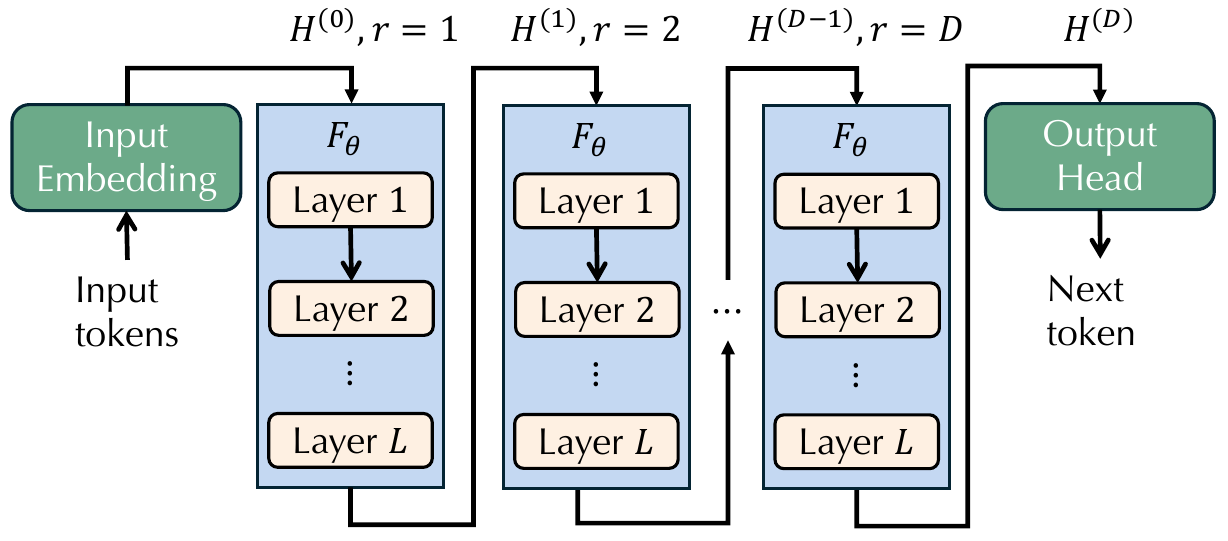}
\caption{Looped Transformer architecture.}
\label{fig:background_looplm}
\end{figure}

\section{Background and Motivation}
\subsection{Looped Transformers}

Conventional Transformers~\cite{attention} process token representations through a stack of layers, each with its own parameters.
Looped architectures reuse a stack of neural network layers across multiple recurrent steps, increasing computational depth without replicating its parameters.
Recent looped language models adopt this architecture to perform additional computation in latent space before generating each token~\cite{ouro,hrmtext,huginn,saunshi2025reasoning, coconut,giannou2023universal}.

Let $F_{\theta}$ denote a Transformer stack containing $L$ causal Transformer layers, and let $H^{(0)}$ denote the input representations.
A basic looped Transformer recursively updates the token representations of the input sequence as
\begin{equation}
    H^{(r)} = F_{\theta}\!\left(H^{(r-1)}\right),
    \qquad r = 1,\ldots,D,
    \label{eq:looped_transformer}
\end{equation}
where $D$ is the recurrence depth.
Each recurrent step executes the entire stack once, yielding $LD$ layer applications while retaining one stack of $L$ layers.
Intermediate steps update latent representations without emitting additional text tokens.
After the final recurrent step, an output head maps the resulting representations to next-token predictions.


\subsection{LLM Serving}

Autoregressive LLM inference consists of two phases: prefill and decoding~\cite{orca}.
Prefill processes all prompt tokens in parallel, computing their attention keys and values and generating the first output token.
Decoding then generates the remaining tokens sequentially, one per step.
A KV cache stores the keys and values of all preceding tokens: it is populated during prefill and extended at every decoding step, so each step reuses the cached ones instead of recomputing them over the entire prefix.
The KV cache grows linearly with sequence length and batch size and occupies GPU memory alongside the model weights.

\paragraph{Iteration-level scheduling.}
Serving systems batch requests to improve GPU utilization.
However, the variability in request arrival times and the differing lengths of generated outputs make it challenging to achieve efficient batching.
Orca~\cite{orca} introduces iteration-level scheduling, which batches new requests and returns finished requests at the iteration level.
Therefore, completed requests can leave the batch, and new requests can be admitted while other requests continue generating

\paragraph{Paged KV-cache management.}
The number of requests that can execute concurrently depends partly on the memory available for their KV caches.
Because output lengths are generally unknown in advance, allocating a contiguous cache region for each request requires managing uncertain growth.
Reserving space for a maximum sequence length can leave substantial capacity unused, while variable-sized allocations can introduce fragmentation.

vLLM~\cite{vllm} addresses these issues through PagedAttention.
It partitions a request's logical KV cache into fixed-size blocks and maps them to physical blocks that need not be contiguous in GPU memory.
This organization reduces fragmentation, enabling more of the available memory to hold useful request state.

\subsection{LLM Post-Training}

Pretrained language models can be adapted through additional training on a target corpus or task.
Continual pretraining (CPT) specifies the training data and objectives, while parameter-efficient fine-tuning (PEFT) determines which parameters are updated.

\paragraph{Continual pretraining.}
CPT continues pretraining on additional text using the next-token prediction objective~\cite{cpt}.
The corpus may contain general-purpose data, domain-specific data, or a mixture of both.
CPT adapts the model's predictive behavior to the training corpus without requiring instruction--response annotations.

\paragraph{Parameter-efficient fine-tuning.}
LLM post-training can update the full model or use PEFT.
PEFT updates a small subset of existing parameters or introduces lightweight trainable components while freezing most pretrained weights.
Low-rank adaptation~\cite{lora} (LoRA) is a widely used PEFT method.
For a pretrained matrix
$W \in \mathbb{R}^{d_{\mathrm{out}}\times d_{\mathrm{in}}}$,
LoRA represents the adapted weight as
\begin{equation}
    W' = W + \frac{\alpha}{k}BA
    \label{eq:lora}
\end{equation}
where $A \in \mathbb{R}^{k\times d_{\mathrm{in}}}$ and $B \in \mathbb{R}^{d_{\mathrm{out}}\times k}$ are trainable matrices, $k$ is the adaptation rank, and $\alpha$ controls the update scale.
PEFT optimizes $A$ and $B$ while keeping $W$ frozen.
When $k \ll \min(d_{\mathrm{in}},d_{\mathrm{out}})$, deploying LoRA adapters over a shared frozen backbone can reduce the additional parameter storage per model variant by approximately $1000\times$ compared with deploying a separate fully fine-tuned model.

\subsection{Motivation}

LLM services receive requests with different task requirements and compute budgets~\cite{routellm, hybridllm, AutoMix, Aegaeon}.
Existing algorithmic approaches vary inference computation through layer pruning, module skipping, early exit, or sparse attention~\cite{shortgpt,ffn-skipllm,adainfer,twilight}.
However, some of these methods perform inconsistently across tasks and can cause severe accuracy degradation, whereas others offer only limited compute savings while satisfying accuracy requirements.
We provide a detailed comparison in Section~\ref{sec:eval}.
System approaches deploy models of different sizes to accommodate different budget tiers.
When GPU capacity is partitioned among these models, changes in their relative demand can leave some partitions underutilized while others accumulate queued requests~\cite{Aegaeon, MuxServe}.
Supporting heterogeneous budgets therefore calls for both useful accuracy--compute operating points and flexible resource sharing across those operating points.

Looped Transformers offer an opportunity to provide high-performance, memory-efficient serving with strong accuracy across user-specified compute budgets.
Our measurements show that reduced recurrence can still retain substantial accuracy (Figure~\ref{fig:intro_accuracy_depth}).
For example, Ouro-2.6B~\cite{ouro} achieves a seven-benchmark average score of 69.15 at two recurrent steps, compared with 73.73 at four steps, using 50\% less computation per token.
A single pretrained model can therefore support different compute budgets with high accuracy by varying its recurrence depth.
A single deployment could improve GPU utilization by pooling capacity as demand shifts across budget tiers and batching compatible work across depths.

However, further improving accuracy at each target depth and efficiently serving mixed-depth requests require more than parameter sharing.
Simply running a pretrained model at different recurrence depths without further adaptation leaves room to improve accuracy.
Token-level scheduling makes shallow requests wait for deeper ones and leaves smaller batches in later recurrent steps.
Allocating KV cache for the maximum depth also wastes memory on shallow requests and limits concurrency.

\section{\sys Design}

\subsection{Overview}
\label{sec:design:overview}

\sys addresses these challenges through a model--system design centered on depth-specific low-rank adaptation.
It trains a separate adapter for each supported depth through continual pretraining with parameter-efficient fine-tuning, while keeping the pretrained backbone frozen (Section~\ref{sec:design:adaptation}).
Serving these adapters over one backbone supports depth-specific optimization without maintaining a full model copy for each depth.

\begin{figure}[t]
    \centering
    \includegraphics[width=\columnwidth]{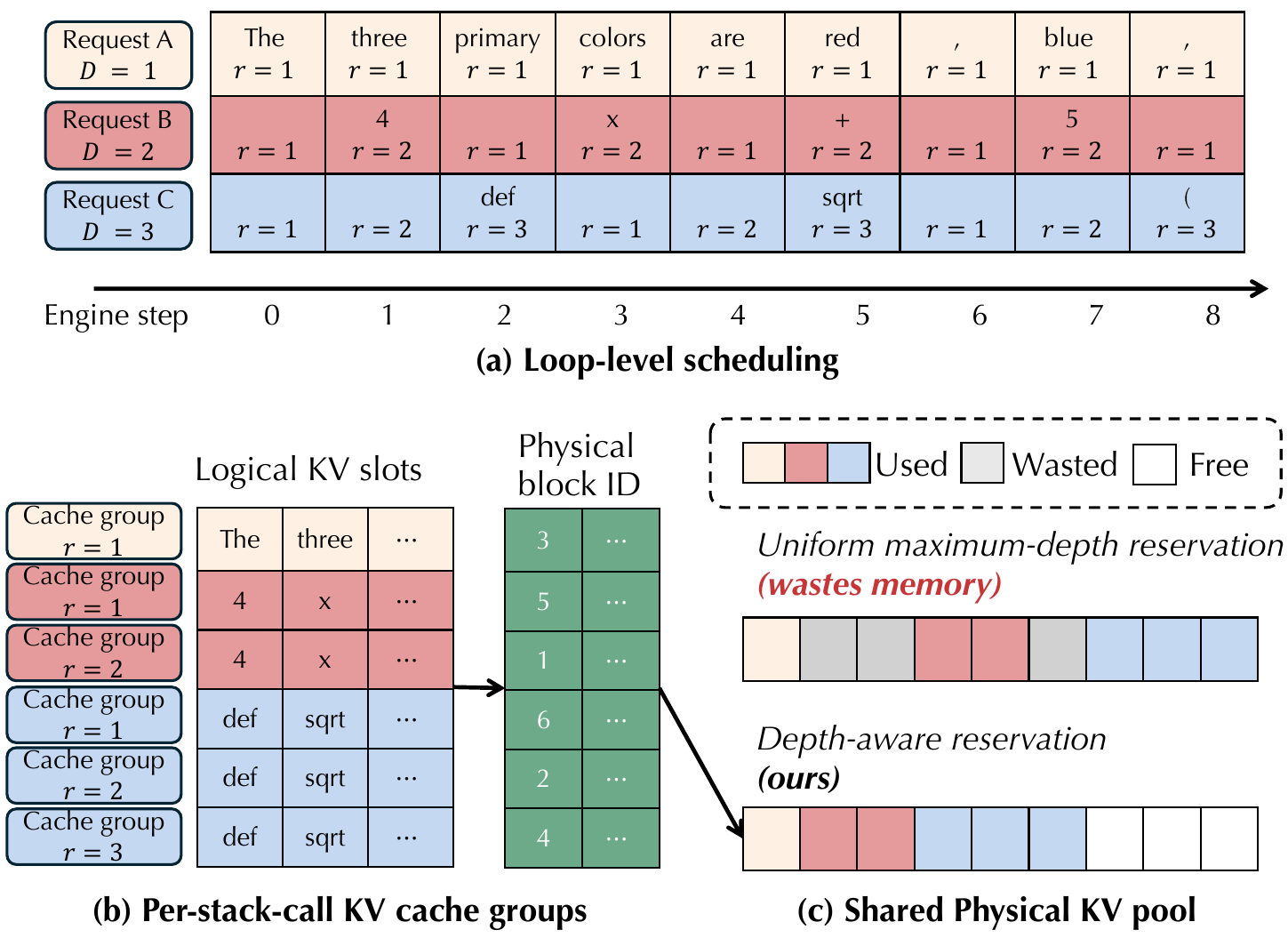}
    \caption{Depth-aware serving in \sys.
    (a) Requests at different recurrence depths share stack passes and advance through tokens independently; tokens are shown only when emitted.
    (b) Per-stack-call KV-cache groups maintain separate mappings for each request's attention histories.
    (c) A shared physical KV pool allocates capacity according to request depth, avoiding reservations for unused calls.}
    \label{fig:design_memory}
\end{figure}

The serving system is designed around these adapters (Section~\ref{sec:design:system}).
We refer to one execution of a complete Transformer stack as a \emph{stack call}.
The engine adopts loop-level scheduling to batch compatible stack calls from requests at different depths and recurrent positions.
A new depth-aware memory-management design maintains separate KV histories for each request and stack call while allocating capacity from a shared pool according to depth.
Figure~\ref{fig:design_memory} illustrates our serving system's loop-level scheduling and depth-aware memory management.

\paragraph{Notation.}
Let $\mathcal D$ denote the supported set of depth configurations and $\Phi_D$ the adapter for depth $D\in\mathcal D$.
We use $N_D$ to denote the number of stack calls per token under configuration $D$.
Request $i$ specifies a depth $D_i\in\mathcal D$ at admission and uses the corresponding adapter $\Phi_{D_i}$ throughout prefill and decoding.
We defer notation specific to the theoretical analysis to Section~\ref{sec:theory} and Appendix~\ref{app:theory}.

\subsection{Depth-Specific Low-Rank Adaptation}
\label{sec:design:adaptation}

\paragraph{Specialization at a fixed depth.}
\sys trains a separate adapter $\Phi_D$ for each supported depth $D$, using the same recurrence configuration during training and inference.
Each adapter is optimized independently, while the pretrained backbone and output layer remain frozen.

\paragraph{Low-rank parameterization.}
For a given adapter $\Phi_D$, the stack-call index $r\in\{1,\ldots,N_D\}$ identifies the subset of its parameters used at the current call.
Let $m$ index the modules (e.g., attention and feed-forward projections) to which we apply low-rank adaptation.
For each adapted module $m$ at stack call $r$, the low-rank update for input $u$ is
\begin{equation}
    \Delta_{D,r,m}(u)
    = \frac{\alpha}{k} B_{D,r,m} A_{D,r,m} u,
\end{equation}
where $A_{D,r,m}\in\mathbb R^{k\times d_m^{\mathrm{in}}}$ and $B_{D,r,m}\in\mathbb R^{d_m^{\mathrm{out}}\times k}$ are trainable matrices, $k$ is the adaptation rank, and $\alpha$ controls the update scale.
The adapter $\Phi_D$ consists of these matrices across the adapted modules and stack calls.

By default, each adapted stack call has its own low-rank matrices.
We also evaluate a shared parameterization that uses the same matrices across calls to the same stack, reducing the total number of trainable adapter parameters (Section~\ref{sec:eval:ablation}).
In both cases, adapters for different target depths are trained independently

\paragraph{Training objective.}
We minimize the cross-entropy loss
\begin{equation}
    \mathcal L_D(\Phi_D)
    = \frac{1}{N}\sum_{j=1}^{N}
      \ell_{\mathrm{CE}}\!\left(f_D(x_j;\Phi_D),y_j\right),
\end{equation}
where $(x_j,y_j)$ is a supervised context--token pair, $N$ is the number of supervised tokens, and $f_D$ returns the logits computed from the final recurrent output.

Continual pretraining follows each model's original pretraining objective and setting.
For instruction-tuned variants, subsequent supervised fine-tuning (SFT) starts from the corresponding adapter and computes the loss on assistant response tokens~\cite{sft}.
Adapter updates are applied at the same locations and stack calls during training and inference.
Model-specific training details are provided in Section~\ref{sec:eval:experimental_setup} and Appendix~\ref{app:eval}.

\subsection{Depth-Aware Serving}
\label{sec:design:system}

Now we describe the serving system co-designed with our depth-specific low-rank adaptation scheme.
To support depth-aware serving, the \sys serving system adopts several techniques, including (1) loop-level scheduling to maintain efficient batching, and (2) a new depth-aware memory-management design to avoid reserving KV-cache space for unused stack calls.

\paragraph{Loop-level scheduling.}
\sys adopts loop-level scheduling~\cite{rrt}, advancing each selected request by one recurrent step per engine iteration.
A recurrent step contains one (e.g., Ouro~\cite{ouro}) or more (e.g., HRM-Text~\cite{hrmtext}) stack calls, depending on the recurrence structure.
The scheduler tracks each request's progress independently. 
Intermediate states are kept in GPU memory so an unfinished recurrence can resume at the same token positions in a later iteration.
Token generation advances only after the request completes its final recurrent step.

Within each recurrent step, the executor preserves the order of stack calls and batches compatible calls to the same stack across requests.
For each stack pass, it selects the adapter parameters for every token according to its request's target depth $D_i$ and current stack-call index $r_i$.
The common backbone operations remain batched, while the low-rank adapter computations are performed using multi-LoRA kernels~\cite{punica, slora}.

Figure~\ref{fig:design_memory}(a) illustrates the case where each recurrent step contains one stack call.
In this decoding batch, requests A, B, and C have depths one, two, and three and emit a token every one, two, and three engine steps, respectively.
At engine step~2, requests A and B have begun new token recurrences, while request C is completing its third call for the current token. 
They share the same stack pass despite their different token positions and recurrent progress.

\paragraph{Depth-aware memory management.}
Each request maintains a separate KV cache for each stack call in its recurrence.
We create one KV-cache group for each stack-call position. Each request maintains a separate block table for every group it uses.
Each block table maps logical token blocks to physical block IDs.

In Figure~\ref{fig:design_memory}(b), request A uses one group, request B uses two, and request C uses three, with six block tables in use across the three groups.
Before each stack pass, the executor selects the block table and KV write locations for each request's current call.
This lets requests at different stack-call positions read and update their own KV caches in the same pass.
A recurrent step with multiple stack calls accesses multiple cache groups.

All cache groups allocate physical blocks from a shared pool, using paged KV allocation~\cite{vllm} and shared capacity for different KV-cache demands~\cite{jenga}.
Each block ID identifies a storage location in the corresponding per-layer KV tensors.
Different requests and different stack-call positions use distinct blocks.
The allocator checks available capacity and allocates blocks only for the $N_{D_i}$ groups required by request $i$.

In Figure~\ref{fig:design_memory}(c), maximum-depth reservation allocates KV-cache space for three stack calls for every request.
\sys allocates space for one, two, and three calls for requests A, B, and C, respectively.
If each call requires the same amount of cache space, this saves one third of the reserved memory.
More generally, let $T_i$ be the number of token positions for which request $i$ has reserved KV-cache space, and let $B_{\mathrm{KV}}$ be the block size in tokens.
The request uses $N_{D_i}\lceil T_i/B_{\mathrm{KV}}\rceil$ block IDs, instead of $N_{\max}\lceil T_i/B_{\mathrm{KV}}\rceil$, where $N_{\max}=\max_{D\in\mathcal D}N_D$.

Before processing new tokens, we allocate KV-cache space in all groups required by the request's depth.
Later recurrent steps use the blocks already allocated to their groups.
We add blocks only when the growing sequence needs more cache space.
When a request finishes or is preempted for recomputation, its blocks are released for use by other requests.
Shallow requests use fewer cache groups, leaving more memory for concurrent requests.
\section{Theoretical Analysis}
\label{sec:theory}

Why should a low-rank adapter trained with plain cross-entropy
improve a looped model that is executed at a \emph{fixed} shallow
depth $D$? One explanation is \emph{compensation}: a deeper
execution performs computation that depth $D$ omits, and the
omission shows up as a gap in the final hidden states. We show that
a depth-$D$ adapter can close part of that gap to first order, and
that doing so lowers the depth-$D$ cross-entropy whenever the deeper
execution's loss advantage outweighs what is lost to low rank and
to nonlinearity. The deeper execution is only a reference for the
analysis; training uses cross-entropy alone.
Appendix~\ref{app:theory} gives complete definitions and proofs.

\paragraph{Setup.}
Fix a target depth $D$ and a reference depth $T$ with more stack
calls, both executed with the frozen backbone and its frozen affine
readout $g(h)=Wh+b$ with $W\in\mathbb R^{V\times d}$, where $d$ is
the hidden width and $V$ the vocabulary size. Let $\mathcal S_D$
index the adapter sites of the depth-$D$ configuration, one site
per independently parameterized LoRA branch, and let
$E=(E_s)_{s\in\mathcal S_D}$ collect the \emph{effective} matrices
$E_s=(\alpha/k)B_sA_s$ of these branches. The forward pass depends
on the factors only through $E_s$ and accepts any matrix there, so
we treat $E$ as a point of the Euclidean space $\mathcal E_D$ of all
such tuples, with norm $\|E\|^2=\sum_s\|E_s\|_{\mathrm F}^2$, and
impose the rank-$k$ constraint only at the end. Let $\mathcal P$ be
the distribution of supervised context--token pairs $(x,y)$ and
$\mathcal P_X$ its marginal over contexts. For a context $x$, let
$H_D(E)(x)\in\mathbb R^d$ be the final hidden state that the
depth-$D$ execution with adapters $E$ feeds into the readout, so
the logits are $WH_D(E)(x)+b$, and let $H_T(0)$ be the same map for
the reference execution, which has no adapters. We regard these
maps as points of the Hilbert space
$\mathcal H=L^2(\mathcal P_X;\mathbb R^d)$ with
$\langle U,U'\rangle_{\mathcal H}=\mathbb E_x[U(x)^\top U'(x)]$, so
two hidden-state maps are close when their hidden states agree on
average over contexts, and write $\|\cdot\|_{\mathrm{op}}$ for
operator (spectral) norms. We need one regularity assumption: the
hidden states depend smoothly on the adapters near $E=0$, with
$K_D$ bounding how nonlinear the dependence is.
\begin{assumption}
\label{ass:theory:smooth}
There are $\rho>0$ and $K_D\ge0$ such that $E\mapsto H_D(E)$ is
differentiable on a neighborhood of the ball $\|E\|\le\rho$ and
$\|\mathrm dH_D(E)-\mathrm dH_D(E')\|_{\mathrm{op}}\le K_D\|E-E'\|$
for all $E,E'$ in this ball.
\end{assumption}

\paragraph{A compensation direction.}
We first ask how well an adapter could close the gap if $H_D$ were
linear in $E$. With no adapters, the two executions differ in
their final states by the gap $\Delta_D=H_T(0)-H_D(0)\in\mathcal H$.
Let $J_D=\mathrm dH_D(0)$ be the Jacobian of the depth-$D$ hidden
states with respect to the adapters, so that
$H_D(E)\approx H_D(0)+J_DE$ for small $E$ (the \emph{linearized
model}), and closing the gap to first order means solving
$J_DE\approx\Delta_D$. Its minimum-norm least-squares solution and
residual are $C_D=J_D^\dagger\Delta_D$ and $u_D=\Delta_D-J_DC_D$,
with $J_D^\dagger$ the Moore--Penrose pseudoinverse: $C_D$ is the
adapter configuration that best closes the gap in the linearized
model, and $u_D$ is the \emph{inaccessible part} of the gap, which
no adapter can express to first order. In general $C_D$ is not
low-rank, so let $C_{D,k}$ be its rank-$k$ truncated SVD, site by
site (keep the $k$ largest singular values of each block
$C_{D,s}$), and set
\begin{equation}
\begin{split}
    \tau_{D,k}^2
    &=\sum_{s\in\mathcal S_D}\sum_{j>k}\sigma_j(C_{D,s})^2
     =\|C_D-C_{D,k}\|^2,\\
    e_{D,k}^2
    &=\|u_D\|_{\mathcal H}^2+\|J_D\|_{\mathrm{op}}^2\,\tau_{D,k}^2 .
\end{split}
\label{eq:theory:residuals}
\end{equation}
By the Eckart--Young--Mirsky
theorem~\cite{eckart1936approximation,mirsky1960symmetric},
$C_{D,k}$ is the rank-$k$ configuration closest to $C_D$, and
$e_{D,k}$ bounds the exact linearized residual
$\|\Delta_D-J_DC_{D,k}\|_{\mathcal H}$
(Appendix~\ref{app:theory:linearization}), which may replace
$e_{D,k}$ below.

\begin{theorem}[Hidden-state compensation]
\label{thm:theory:approximation}
Under Assumption~\ref{ass:theory:smooth}, applying a fraction
$\eta\in[0,1]$ of the truncated correction, $E_\eta=\eta C_{D,k}$
with $\eta\|C_{D,k}\|\le\rho$, gives a rank-$k$ adapter with
\begin{equation}
\begin{split}
    &\|H_D(E_\eta)-H_T(0)\|_{\mathcal H}\\
    &\quad\le(1-\eta)\|\Delta_D\|_{\mathcal H}
      +\eta\,e_{D,k}
      +\tfrac12K_D\eta^2\|C_{D,k}\|^2 .
\end{split}
\label{eq:theory:approximation}
\end{equation}
If $e_{D,k}<\|\Delta_D\|_{\mathcal H}$, then for every admissible
$\eta>0$ satisfying
$K_D\eta\|C_{D,k}\|^2<2(\|\Delta_D\|_{\mathcal H}-e_{D,k})$,
the right-hand side is strictly below $\|\Delta_D\|_{\mathcal H}$.
Thus, the adapted depth-$D$ execution is closer to the reference
than the frozen backbone at the same depth.
\end{theorem}

In words, a step of size $\eta$ removes a fraction $\eta$ of the
gap, pays $\eta\,e_{D,k}$ for the inaccessible part and the rank
truncation, and pays $\tfrac12K_D\eta^2\|C_{D,k}\|^2$ for leaving
the linear regime; a large correction norm can require a smaller step to control the nonlinear remainder. 

\paragraph{From compensation to a lower loss.}
Closeness to the reference matters only if it lowers the loss, so
we now connect the two. Let
\begin{equation}
\begin{split}
    \mathcal L(U)
    &=\mathbb E_{(x,y)\sim\mathcal P}\,
      \ell_{\mathrm{CE}}(WU(x)+b,y),\\
    \mathcal R_D(E)&=\mathcal L(H_D(E)),\qquad
    \Gamma_D=\mathcal R_D(0)-\mathcal L(H_T(0))
\end{split}
\label{eq:theory:risk}
\end{equation}
be the expected cross-entropy of a hidden-state map
$U\in\mathcal H$, the loss of the adapted depth-$D$ model, and the
loss advantage of the reference execution. Cross-entropy is convex
in the logits and the frozen readout is affine, so $\mathcal L$ is
convex in $U$. Its gradient $q_D=\nabla\mathcal L(H_D(0))\in\mathcal H$
at the frozen backbone therefore satisfies
$\langle q_D,\Delta_D\rangle_{\mathcal H}\le-\Gamma_D$: when
$\Gamma_D>0$, $\Delta_D$ is a descent direction in hidden-state space, with directional derivative at most $-\Gamma_D$. The low-rank correction $C_{D,k}$ preserves this descent whenever $\mu_{D,k}=\Gamma_D-\|q_D\|_{\mathcal H}\,e_{D,k}>0$.

\begin{theorem}[Fixed-depth loss improvement]
\label{thm:theory:improvement}
Under Assumption~\ref{ass:theory:smooth}, $\mathcal R_D$ has a
$\beta_D$-Lipschitz gradient ($\beta_D$-smoothness) on the ball
$\|E\|\le\rho$ for an explicit constant $\beta_D$
(Appendix~\ref{app:theory:risk}), and every $E_\eta$ as in
Theorem~\ref{thm:theory:approximation} satisfies
\begin{equation}
\begin{split}
    \mathcal R_D(E_\eta)-\mathcal R_D(0)
    &\le-b_{D,k}(\eta),\\
    b_{D,k}(\eta)
    &=\eta\,\mu_{D,k}-\tfrac12\beta_D\eta^2\|C_{D,k}\|^2 .
\end{split}
\label{eq:theory:improvement}
\end{equation}
If $\mu_{D,k}>0$, then for every admissible $\eta>0$ satisfying
$\beta_D\eta\|C_{D,k}\|^2<2\mu_{D,k}$, we have $b_{D,k}(\eta)>0$.
Thus, the adapted model has strictly lower cross-entropy than
the frozen backbone at depth $D$.
\end{theorem}

This is the usual descent-lemma trade-off: a first-order decrease
at rate $\mu_{D,k}$ against a curvature penalty that is negligible
for small steps.

\paragraph{From the constructed to the trained adapter.}
Training does not produce $E_\eta$ but some rank-$k$ adapter
$\widehat E_D$. Fix a class of rank-$k$ adapters containing both.
If training brings the empirical loss of $\widehat E_D$ within
$\varepsilon_{\mathrm{opt},D}$ of the best value in the class
(optimization error), and empirical and population losses differ
by at most $\gamma_D$ over the class (generalization gap), then
\begin{equation}
    \mathcal R_D(\widehat E_D)-\mathcal R_D(0)
    \le-b_{D,k}(\eta)+\varepsilon_{\mathrm{opt},D}+2\gamma_D.
\label{eq:theory:trained}
\end{equation}
The bound combines the constructed adapter’s guaranteed loss decrease with optimization error and a uniform generalization bound. The trained adapter improves on the frozen backbone whenever $b_{D,k}(\eta)>\varepsilon_{\mathrm{opt},D}+2\gamma_D$. 
Appendix~\ref{app:theory:generalization} bounds $\gamma_D$ at
rate $O(\sqrt{d_\phi\log(\cdot)/n})$ for $d_\phi$ adapter parameters
and $n$ independent training sequences; we do not bound
$\varepsilon_{\mathrm{opt},D}$.

\paragraph{Why one adapter per depth.}
The constructed correction $C_D$ is determined by the depth-$D$
Jacobian $J_D$ and gap $\Delta_D$ and can therefore vary across
depths; intuitively, the adapter at depth $D$ learns to anticipate what the omitted stack calls would have done to the hidden state.
This motivates the use of a separate adapter per depth to accommodate depth-dependent compensation requirements.
The theorems give sufficient conditions for a lower fixed-depth cross-entropy; Appendix~\ref{app:theory:scope} states their scope.

\section{Evaluation}
\label{sec:eval}
We evaluate \sys in terms of accuracy at fixed recurrence depths, serving throughput, and latency under heterogeneous compute budgets.
We assess depth-specific adaptation (Section~\ref{sec:eval:depth_specific_adaptation}) and system optimizations (Section~\ref{sec:eval:system_optimizations}).
We also compare with algorithmic (Section~\ref{sec:eval:algorithmic_approaches}) and systems approaches (Section~\ref{sec:eval:system_approaches}), examine hidden-state compensation (Section~\ref{sec:eval:empirical_support}), and conduct ablation studies (Section~\ref{sec:eval:ablation}).
This section summarizes the experimental setup and presents the main results, with further details and additional results in Appendix~\ref{app:eval}.

\subsection{Experimental Setup}
\label{sec:eval:experimental_setup}

\paragraph{Hardware.}
We conducted post-training and accuracy evaluations using 40 A100 GPUs and 32 H100 GPUs.
For serving latency and throughput evaluations, we used servers equipped with L4 or H100 GPUs.

\paragraph{Implementation.}
We implement the post-training pipeline of \sys using
NeMo Megatron Bridge, Megatron Core, and Transformer Engine~\cite{megatron}.
The serving system of \sys is built on top of vLLM~\cite{vllm}.
We evaluate model quality using LM Evaluation Harness~\cite{eval-harness} and EvalPlus~\cite{evalplus}.

\paragraph{Models and adapters.}
We evaluate \sys on HRM-Text-1B~\cite{hrmtext} and Ouro-2.6B~\cite{ouro}, using Qwen3 base models (1.7B, 4B, 8B and 14B)~\cite{qwen3} and Gemma 3 models (4B)~\cite{gemma3} as baselines.
All baseline models are used for inference only and are not fine-tuned.
For HRM-Text, we use $D=H(L+1)/2$, with depths 1--4 corresponding to $(H,L)=(1,1),(2,1),(2,2),(2,3)$.
$H$ is the number of high-level cycles and $L$ the number of low-level updates per cycle. 
For Ouro, we consider recurrence depths $D \in \{1,2,3,4\}$.

We train and evaluate both call-specific and shared LoRA adapters.
For HRM-Text, we evaluate ranks $k \in \{8,16,32,64\}$ and additionally consider DoRA.
For Ouro, we evaluate $k \in \{32,64\}$.
The adapter scaling is $\alpha=2k$.

\paragraph{Baselines.}
We compare \sys with both algorithmic and system approaches.
We consider the following algorithmic baselines:
\begin{itemize}[topsep=1pt, itemsep=0pt]
    \item \textbf{Frozen} executes the original pretrained
    model without adapters at each evaluated recurrence
    depth.
    \item \textbf{ShortGPT and ShortGPT-gen}~\cite{shortgpt} reduce computation based on Block Influence.
    ShortGPT removes low-influence layers, while ShortGPT-gen skips them only during prompt processing and retains all layers for generated tokens.
    \item \textbf{AdaInfer}~\cite{adainfer} uses lightweight classifiers to enable early exit when intermediate predictions are likely to match the final output.
    \item \textbf{FFN-SkipLLM}~\cite{ffn-skipllm} reduces decoding cost by adaptively skipping feed-forward blocks while preserving attention computation.
    \item \textbf{Twilight}~\cite{twilight} uses hierarchical top-$p$ pruning to adaptively select tokens for sparse attention, reducing attention computation during decoding.
\end{itemize}

For systems baselines, we deploy models of different sizes to serve different budget tiers and compare two GPU allocation policies.
Static allocation assigns each model a fixed share of GPU capacity, while dynamic allocation can adjust these shares based on the workload.

We additionally evaluate three ablated variants of \sys: without loop-level scheduling, without fine-grained memory management, and without both.
These comparisons focus exclusively on inference latency and throughput.

\begin{figure}[t]
    \centering
    \includegraphics[width=\columnwidth]{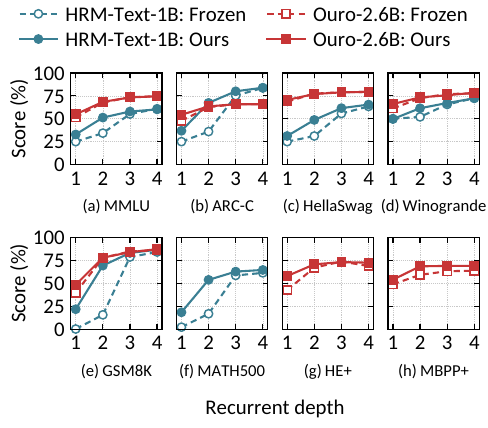}
    \caption{Effect of depth-specific low-rank adaptation across recurrent depths.
    Dashed lines denote Frozen; solid lines denote Ours with LoRA adapters ($k=64$).
    Panels (a)--(f) report accuracy, while (g)--(h) report pass@1 on HumanEval+ (HE+) and MBPP+.}
    \label{fig:eval_depth_specific_lora}
\end{figure}

\subsection{Effectiveness of Depth-Specific Adaptation}
\label{sec:eval:depth_specific_adaptation}

We first evaluate whether depth-specific low-rank adaptation improves model quality at fixed recurrence depths.
Figure~\ref{fig:eval_depth_specific_lora} compares each frozen backbone with rank-64 LoRA adapters trained independently for each target depth.
In deployment, \sys adapts only reduced-depth configurations and uses the unadapted backbone at its default depth ($D=4$).
We include adaptation at $D=4$ here only as a control, comparing the gains at reduced depths with those from additional training at the default depth.

Table~\ref{tab:depth_specific_lora_mean} shows that adaptation improves the mean benchmark score at every evaluated depth for both models.
The largest gains are 27.68 percentage points for HRM-Text-1B at depth 2 and 6.53 points for Ouro-2.6B at depth 1, compared with 1.19 and 1.55 points, respectively, at the default depth.
These results suggest that adaptation is particularly beneficial at reduced depths, although individual benchmark scores can still decline.

\begin{table}[t]
    \centering
    \caption{Mean benchmark scores (\%) for Frozen and Ours (LoRA, rank-64) at each recurrent depth.}
    \label{tab:depth_specific_lora_mean}
    \small
    \setlength{\tabcolsep}{4pt}
    \begin{tabular}{@{}lcrrr@{}}
        \toprule
        Model & Depth & Frozen & Ours & Gain (pp) \\
        \midrule
        \multirow{4}{*}{\shortstack[l]{\textbf{HRM-Text-1B}\\(6 benchmarks)}}
          & 1 & 21.23 & \textbf{31.80} & +10.57 \\
          & 2 & 30.98 & \textbf{58.66} & +27.68 \\
          & 3 & 64.82 & \textbf{68.76} & +3.94 \\
          & 4 & 70.99 & \textbf{72.18} & +1.19 \\
        \midrule
        \multirow{4}{*}{\shortstack[l]{\textbf{Ouro-2.6B}\\(7 benchmarks)}}
          & 1 & 51.49 & \textbf{58.02} & +6.53 \\
          & 2 & 69.16 & \textbf{71.35} & +2.19 \\
          & 3 & 73.89 & \textbf{74.25} & +0.36 \\
          & 4 & 73.73 & \textbf{75.28} & +1.55 \\
        \bottomrule
    \end{tabular}
\end{table}

\begin{figure}[!t]
    \centering
    \includegraphics[width=0.98\columnwidth]{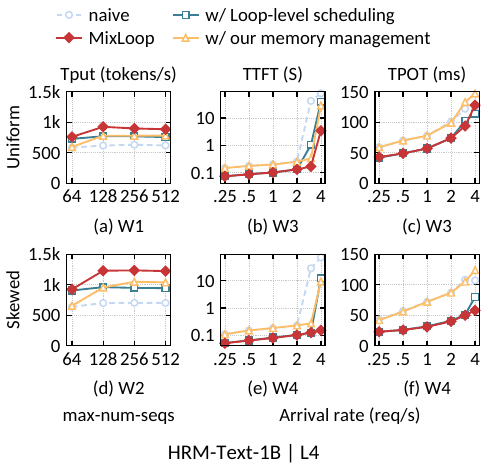}
    \caption{Effect of system optimizations on HRM-Text-1B serving on an NVIDIA L4 GPU.
    Columns report offline throughput, TTFT, and TPOT; rows show uniform and skewed depth distributions. Naive disables both optimizations.}
    \label{fig:eval_system_optimizations_l4_hrm_text_1b}
\end{figure}

\subsection{Effectiveness of System Optimizations}
\label{sec:eval:system_optimizations}

\begin{figure}[t]
    \centering
    \includegraphics[width=0.98\columnwidth]{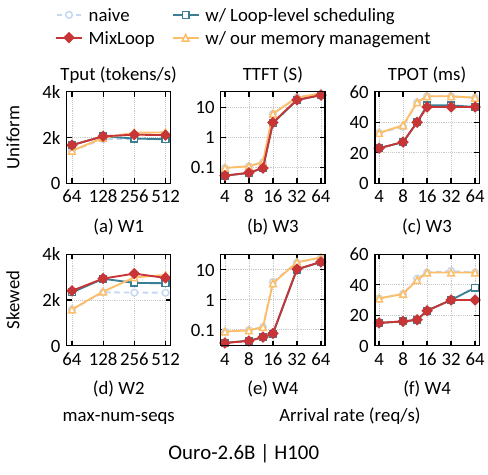}
    \caption{Throughput and online latency of Ouro-2.6B on an NVIDIA H100 GPU with different system optimizations.
    The panel layout and system variants follow Figure~\ref{fig:eval_system_optimizations_l4_hrm_text_1b}.}
    \label{fig:eval_system_optimizations_h100_ouro_2p6b}
\end{figure}

We evaluate the throughput and latency benefits of loop-level scheduling and depth-aware memory management (Figures~\ref{fig:eval_system_optimizations_l4_hrm_text_1b} and~\ref{fig:eval_system_optimizations_h100_ouro_2p6b}).
We compare \sys with Naive (neither optimization), scheduling only, and memory management only.
For this comparison, all variants use LoRA rank-64 adapters, including at $D=4$.
Each workload contains 1,024 requests with uniform or skewed distributions over requested depths 1--4 to model different mixes of user-specified compute budgets.
Offline workloads W1 and W2 vary the concurrency limit from 64 to 512.
Online workloads W3 and W4 fix this limit at 128 and report time to first token (TTFT) and time per output token (TPOT).

\paragraph{Offline throughput.}
Both optimizations contribute to throughput, with larger gains under the skewed workload.
Under W2 with a concurrency limit of 256, \sys improves throughput over Naive by 75.4\% on L4 and 35.7\% on H100.
At larger concurrency limits, depth-aware memory management enables more concurrent requests and provides additional gains over scheduling alone.

\paragraph{Online latency.}
Loop-level scheduling reduces token latency, while depth-aware memory management provides additional benefits at higher arrival rates.
Under W4 on L4 at 4 requests/s, scheduling lowers TPOT from 107 to 80\,ms.
Adding memory management further reduces TPOT to 58\,ms and lowers TTFT from 12.21\,s to 0.15\,s.
On H100, scheduling accounts for most of the latency improvement, while adding memory management further reduces TPOT from 38 to 30\,ms under W4 at 64 requests/s.

\begin{figure}[!t]
    \centering
    \includegraphics[width=\columnwidth]{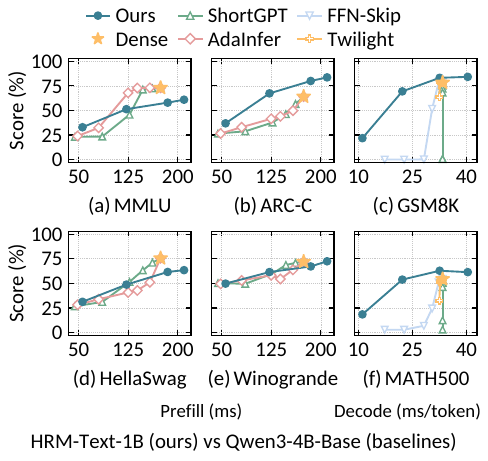}
    \caption{Accuracy--latency trade-offs for HRM-Text-1B (Ours) and Qwen3-4B-Base (baselines) on an NVIDIA L4 GPU with batch size 1.
    Ours uses rank-64 LoRA at depths 1--3 and the unadapted backbone at depth 4.
    Dynamic-baseline points pair eager-mode accuracy with static CUDA-graph latency proxies that exclude decision overheads.}
    \label{fig:eval_accuracy_latency_qwen3_4b_base_graph}
\end{figure}

\subsection{Comparison with Algorithmic Approaches}
\label{sec:eval:algorithmic_approaches}

We next compare the accuracy--latency trade-offs of \sys and algorithmic baselines.
Figure~\ref{fig:eval_accuracy_latency_qwen3_4b_base_graph} compares HRM-Text-1B with baselines applied to Qwen3-4B-Base on an NVIDIA L4 GPU, using batch size 1 for latency measurements.
For AdaInfer, FFN-SkipLLM, and Twilight, we pair eager-mode accuracy with static CUDA-graph latency proxies that omit dynamic decision overheads.

At depth 2, \sys reduces decode latency by 45\% while retaining 82\% and 88\% of its unadapted depth-4 scores on GSM8K and MATH500.
For FFN-SkipLLM at a skipping ratio of 0.25, the latency proxy indicates a 16\% reduction, but its scores fall to 0.15\% and 6.80\%, respectively.
Twilight largely preserves accuracy at $p=0.95$, with only a 2\% reduction in proxy latency.

In practical deployments, dynamic baselines incur decision overheads and may face additional batching costs from request-dependent execution paths.
Accounting for these costs may widen the performance advantage of \sys beyond that shown by our single-request comparison.

\subsection{Comparison with System Approaches}
\label{sec:eval:system_approaches}

\begin{figure}[t]
  \centering
  \includegraphics[width=\columnwidth]{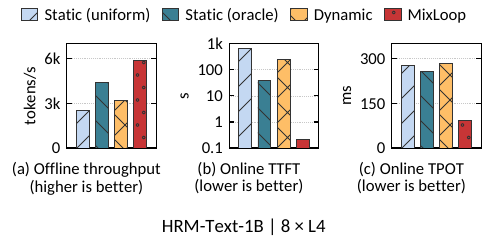}
  \caption{Comparison with system approaches.}
  \label{fig:eval_system_approaches}
\end{figure}

We compare \sys with multi-model serving under changing demand across budget tiers (Figure~\ref{fig:eval_system_approaches}).
On eight L4 GPUs (AWS g6.48xlarge), \sys runs eight HRM-Text-1B replicas, each serving all recurrence depths.
The baselines deploy Qwen3-Base models (1.7B, 4B, 8B, and 14B) with three GPU allocation policies.
Uniform static allocation divides GPUs equally among models.
Oracle static allocation selects a fixed partition using full-workload knowledge and measured model throughput.
Dynamic allocation redistributes GPUs at the phase boundary.
The workload contains two phases of 8,192 requests each, shifting from a uniform budget distribution to one favoring higher budgets.
We set the concurrency limit to 512 per engine and match output-token counts per request across methods.

\paragraph{Offline throughput.}
We measure throughput across both phases, including dynamic reallocation overhead.
\sys achieves $2.36\times$, $1.35\times$, and $1.85\times$ the throughput of uniform static, oracle static, and dynamic allocation.

\paragraph{Online latency.}
At a total arrival rate of 16 requests/s, \sys achieves lower p99 TTFT and TPOT than all three baselines.
Compared with oracle static allocation, the best baseline on both metrics, \sys reduces p99 TTFT from 38.5\,s to 0.208\,s and p99 TPOT from 256\,ms to 93\,ms.
TTFT includes request queueing time.

\begin{table}[t]
  \centering
  \caption{Held-out CPT loss reductions relative to frozen depth $D$ (nats/token; $T=4$). Comp.\ and Rest retain or remove the component of the trained hidden-state change along $\Delta_D$, respectively; their effects are not additive.}
  \label{tab:eval:compensation}
  \footnotesize
  \setlength{\tabcolsep}{3pt}
  \begin{tabular}{@{}c rrrr @{\hspace{8pt}} rrrr@{}}
    \toprule
    & \multicolumn{4}{c}{HRM-Text-1B}
    & \multicolumn{4}{c}{Ouro-2.6B} \\
    \cmidrule(lr){2-5}\cmidrule(lr){6-9}
    $D$ & $\Gamma_D$ & Ours & Comp. & Rest
        & $\Gamma_D$ & Ours & Comp. & Rest \\
    \midrule
    1 & 4.672 & 4.435 & 4.634 & $-0.527$
      & 0.486 & 0.479 & 0.435 & 0.151 \\
    2 & 0.214 & 0.192 & 0.207 & $-0.037$
      & 0.083 & 0.167 & 0.069 & 0.120 \\
    3 & 0.023 & 0.031 & 0.021 & 0.010
      & 0.008 & 0.111 & 0.006 & 0.106 \\
    4 & 0 & 0.015 & --- & ---
      & 0 & 0.105 & --- & --- \\
    \bottomrule
  \end{tabular}
\end{table}

\subsection{Empirical Support for Theoretical Analysis}
\label{sec:eval:empirical_support}

We examine the hidden-state compensation described in Section~4 using trained rank-64 LoRA adapters.
We evaluate these adapters on 8,000 HRM-Text-1B and 2,000 Ouro-2.6B held-out CPT sequences, using training-consistent loss masking and token weighting and frozen (T=4) as the reference. 
In Table~\ref{tab:eval:compensation}, retaining only the projected hidden-state change along $\Delta_D$ (Comp.) yields approximately 91--108\% of the trained adapter's loss reduction for HRM-Text-1B at $D=1,2$ and Ouro-2.6B at $D=1$.
For Ouro at $D=2,3$, most of the loss reduction remains in the Rest intervention.
These results suggest that hidden-state compensation can contribute to the loss reduction achieved by depth-specific adaptation at reduced recurrence depths.

\subsection{Ablation Study}
\label{sec:eval:ablation}

\begin{figure}[t]
    \centering
    \includegraphics[width=\columnwidth]{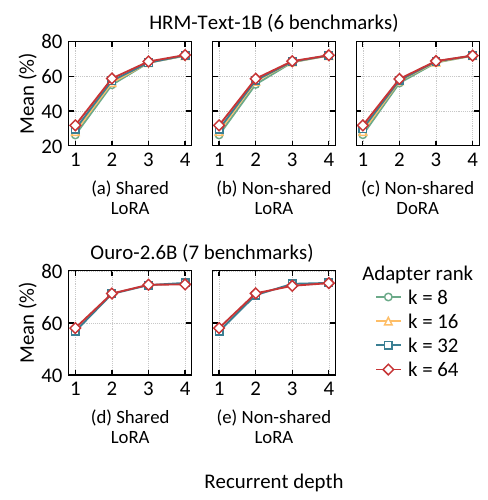}
    \caption{Effects of adapter rank, parameter sharing, and adaptation method across recurrence depths. Scores are unweighted means (\%) over six benchmarks for HRM-Text-1B (top) and seven for Ouro-2.6B (bottom).}
    \label{fig:eval_adapter_ablation}
\end{figure}

Finally, we conduct an ablation study to examine how adapter rank, parameter sharing, and adaptation method affect model quality at fixed recurrence depths (Figure~\ref{fig:eval_adapter_ablation}).

\paragraph{Adapter rank.}
Higher ranks mainly benefit shallow depths.
For HRM-Text-1B with call-specific LoRA, increasing $k$ from 8 to 64 improves the mean score by 5.55 percentage points at depth 1.
Gains at greater depths are smaller, and higher rank does not always improve accuracy.

\paragraph{Parameter sharing.}
At the same rank and depth, shared and call-specific LoRA differ by at most 0.78 percentage points across both models, with neither consistently performing better.
Sharing can therefore reduce adapter storage while maintaining similar mean scores.

\paragraph{LoRA versus DoRA.}
On HRM-Text-1B, DoRA yields small, mixed changes relative to LoRA, providing no consistent accuracy advantage.
\section{Related Work}
\label{sec:related_work}

\paragraph{Elastic LLM Inference.}
Prior work adjusts inference cost through pruning, conditional execution, and attention sparsity.
ShortGPT~\cite{shortgpt} removes redundant layers, while FFN-SkipLLM~\cite{ffn-skipllm} adaptively skips feed-forward blocks
AdaInfer~\cite{adainfer} enable early-exit inference through intermediate supervision and learned exit classifiers, respectively.
Twilight~\cite{twilight} adjusts attention sparsity through hierarchical top-$p$ pruning.
\sys uses recurrence depth to control computation, with each request specifying its own depth.

\paragraph{Looped Transformers.}
Huginn~\cite{huginn} and Ouro~\cite{ouro} scale latent computation by repeatedly applying a shared Transformer stack.
Mixture-of-Recursions~\cite{mor} learns token-level recursion depths, while LoopFormer~\cite{loopformer} uses mixed-depth training and budget conditioning to improve quality across
loop counts.
Relaxed Recursive Transformers~\cite{rrt} relax weight tying with per-recursion low-rank adapters, jointly training the shared backbone and adapters.
\sys applies LoRA~\cite{lora} to a frozen pretrained recurrent backbone, learning a separate adapter configuration for each target total recurrence depth.

\paragraph{System Optimizations for LLM Serving.}
Orca~\cite{orca} introduced iteration-level scheduling, and PagedAttention~\cite{vllm} enables paged KV-cache management.
Jenga~\cite{jenga} manages heterogeneous state sizes and access patterns through shared allocation and customizable caching.
S-LoRA~\cite{slora} and Punica~\cite{punica} efficiently serve multiple adapters sharing a base model.
These systems target non-looped models.
To enable efficient mixed-depth serving of looped language models, we co-design the \sys serving system around the depth-specific low-rank adaptation scheme, adopting loop-level scheduling and a new depth-aware memory-management design.
\section{Conclusion}
We presented \sys, a system for serving looped language models under heterogeneous, user-specified recurrence budgets.
\sys co-designs depth-specific low-rank adaptation with loop-level scheduling and depth-aware memory management.
Our theoretical analysis establishes sufficient conditions for depth-specific adaptation to reduce cross-entropy at a fixed depth, and our evaluation shows that \sys improves accuracy, especially at reduced depths, while increasing throughput and reducing latency.
Together, these results show how model adaptation and serving-system design can make recurrence depth a practical control for accommodating diverse compute requirements.



\bibliography{example_paper}
\bibliographystyle{mlsys2025}

\clearpage

\renewcommand{\thetheorem}{\thesection.\arabic{theorem}}
\renewcommand{\theequation}{\thesection.\arabic{equation}}
\makeatletter
\@ifundefined{theHtheorem}{}{%
  \renewcommand{\theHtheorem}{\thesection.\arabic{theorem}}}
\@ifundefined{theHequation}{}{%
  \renewcommand{\theHequation}{\thesection.\arabic{equation}}}
\makeatother
\setcounter{theorem}{0}
\setcounter{equation}{0}

\section{Proofs and Additional Theoretical Analysis}
\label{app:theory}

This appendix contains complete definitions and proofs for
Section~\ref{sec:theory}. Appendix~\ref{app:theory:setup} fixes
notation and states Assumption~\ref{ass:theory:smooth} precisely.
Appendix~\ref{app:theory:linearization} studies the linearized
compensation problem: a least-squares lemma behind $C_D$ and $u_D$,
and a truncation lemma behind $\tau_{D,k}$ and $e_{D,k}$.
Appendices~\ref{app:theory:approximation} and~\ref{app:theory:risk}
prove Theorems~\ref{thm:theory:approximation}
and~\ref{thm:theory:improvement}, a corollary on the rank needed
for $\mu_{D,k}>0$, and the trained-adapter
bound~\eqref{eq:theory:trained}.
Appendix~\ref{app:theory:generalization} proves a finite-sample
bound on the generalization gap $\gamma_D$, and
Appendix~\ref{app:theory:scope} states the scope of the results.

\subsection{Setup, Notation, and the Regularity Assumption}
\label{app:theory:setup}

\paragraph{Depth configurations and stack calls.}
As in Section~\ref{sec:design:overview}, a depth configuration $D$
fixes a sequence of $N_D$ \emph{stack calls}, each of which applies
one complete Transformer stack (all of its attention and feed-forward
layers) once. For Ouro, stack call $r$ is the $r$-th recurrent step
and $N_D=D$. For HRM-Text, $D$ selects a pair $(H,L)$; each of the
$H$ cycles applies the low-level (L) stack $L$ times and then the
high-level (H) stack once, so $N_D=H(L+1)$, which equals $2D$ for
the HRM-Text configurations of Section~\ref{sec:eval:experimental_setup}.
The reference depth $T$ is a configuration of the same kind with
$N_T>N_D$ stack calls, executed with the frozen backbone and no
adapters.

\paragraph{Adapter sites and the parameter space.}
An \emph{adapter site} is one independently parameterized LoRA
branch of the depth-$D$ configuration. Sites are indexed by
$s\in\mathcal S_D$, and $d_s^{\mathrm{in}}$ and $d_s^{\mathrm{out}}$
denote the input and output dimensions of the projection to which
the branch is attached. Two conventions make the count precise.
First, if one pair of factors is reused in several stack calls (the
shared parameterization of Section~\ref{sec:design:adaptation}), it
is a single site; the non-shared parameterization has a separate
site for every adapted pair $(r,m)$ of stack call and projection
module. For HRM-Text, only the calls covered by the exported adapter
carry branches; a call without a branch contributes no site. Second,
if the implementation fuses several projections into one matrix (for
example the query, key, and value projections) and trains a single
LoRA branch on the fused matrix, the fused projection is a single
site. Splitting such a branch into per-projection matrices after
training changes the storage format, not the parameterization, so
the count is unaffected.

A rank-$k$ branch with $k\ge1$ has the form
\begin{equation}
 E_s=\kappa B_sA_s,\qquad \kappa=\alpha/k,
 \label{eq:app:lora_branch}
\end{equation}
with $A_s\in\mathbb R^{k\times d_s^{\mathrm{in}}}$ and
$B_s\in\mathbb R^{d_s^{\mathrm{out}}\times k}$. We call $E_s$ the
\emph{effective matrix} of the branch, because the forward pass
depends on $A_s$ and $B_s$ only through their product. This
observation lets us work on the linear space of all effective
matrices,
\begin{equation}
\begin{split}
 \mathcal E_D&=\prod_{s\in\mathcal S_D}
 \mathbb R^{d_s^{\mathrm{out}}\times d_s^{\mathrm{in}}},\\
 \langle E,E'\rangle&=\sum_{s\in\mathcal S_D}
   \operatorname{tr}(E_s^\top E'_s),\qquad
 \|E\|^2=\sum_{s\in\mathcal S_D}\|E_s\|_{\mathrm F}^2,
\end{split}
 \label{eq:app:parameter_space}
\end{equation}
rather than on the set of rank-$k$ factorizations. Because the
forward pass accepts any matrix $E_s$ at each site, whether or not
its rank is at most $k$, the hidden-state map $H_D(E)$ introduced
below exists for every $E\in\mathcal E_D$, so we can differentiate
it and solve least-squares problems in a Euclidean space. The
rank-$k$ configurations form the subset
$\mathcal E_{D,k}=\{E\in\mathcal E_D:\operatorname{rank}E_s\le k
\text{ for all }s\}$, which is not a linear subspace; we return to
it by truncating singular values in
Appendix~\ref{app:theory:linearization}. Throughout, norms and
inner products of adapter configurations are those
in~\eqref{eq:app:parameter_space}; an unsubscripted
$\langle\cdot,\cdot\rangle$ denotes this inner product except where
a proof says otherwise. For a bounded linear map $\mathsf M$ between
normed spaces, $\|\mathsf M\|_{\mathrm{op}}$ is its operator norm,
the largest factor by which it can stretch a vector; for the readout
matrix $W$ this is the spectral norm, and for a map
$\mathsf M:\mathcal E_D\to\mathcal H$ into the Hilbert space defined
next it is $\sup_{\|E\|\le1}\|\mathsf ME\|_{\mathcal H}$.

\paragraph{The hidden-state map.}
We now define the map $E\mapsto H_D(E)$ whose derivative the
analysis uses. The backbone has hidden width $d$ and vocabulary size
$V$, and its frozen readout is $g(h)=Wh+b$ with
$W\in\mathbb R^{V\times d}$ and $b\in\mathbb R^V$; this readout
carries no LoRA branch. For a context $x$ (the tokens preceding the
prediction position) and adapters $E\in\mathcal E_D$, let
$H_D(E)(x)\in\mathbb R^d$ be the hidden state that the depth-$D$
execution feeds into the readout at the prediction position: the
output of the last stack call at the last position of $x$, after
the final normalization. Each $E_s$ acts where its branch is
inserted in the network, after any normalization that precedes the
adapted projection. The keys and values of earlier positions are
computed by the same adapted model, so the derivative with respect
to $E$ includes their dependence on $E$. A single adapter
configuration $E$ is shared by all contexts.

Let $\mathcal P$ be the distribution of supervised context--token
pairs $(x,y)$, and let $\mathcal P_X$ be its marginal over contexts
$x$. (Appendix~\ref{app:theory:generalization} identifies
$\mathcal P$ precisely for token-averaged training.) Hidden-state
maps live in the Hilbert space
\begin{equation}
 \mathcal H=L^2(\mathcal P_X;\mathbb R^d),\quad
 \langle U,U'\rangle_{\mathcal H}
 =\mathbb E_{x\sim\mathcal P_X}\bigl[U(x)^\top U'(x)\bigr],
 \label{eq:app:hilbert}
\end{equation}
the space of functions from contexts to $\mathbb R^d$ with finite
mean squared norm. Two such maps are close in $\mathcal H$ when
their hidden states are close on average over contexts. We write
$H_D^0=H_D(0)$ and $H_T^0=H_T(0)$ for the two executions of the
frozen backbone. Since $H_D(E)(x)$ and $H_T^0(x)$ are outputs of the
final normalization layer, their norms are bounded uniformly in
$x$, so these maps lie in $\mathcal H$ for every $E$.

\paragraph{The regularity assumption.}
Assumption~\ref{ass:theory:smooth} asks for one thing: that $H_D$
be smooth in $E$ near $E=0$. Precisely, let
$\mathcal B_\rho=\{E\in\mathcal E_D:\|E\|\le\rho\}$ be the closed
ball of radius $\rho$ about the unadapted configuration $E=0$.
Assumption~\ref{ass:theory:smooth} states that there are constants
$\rho>0$ and $K_D\ge0$ such that $H_D:\mathcal E_D\to\mathcal H$ is
Fr\'echet differentiable on an open set containing
$\mathcal B_\rho$, with derivative
$\mathrm dH_D(E):\mathcal E_D\to\mathcal H$ at $E$, and
\begin{equation}
\begin{split}
 &\|\mathrm dH_D(E)-\mathrm dH_D(E')\|_{\mathrm{op}}
 \le K_D\|E-E'\|\\
 &\quad\text{for all }E,E'\in\mathcal B_\rho .
\end{split}
 \label{eq:app:derivative_lipschitz}
\end{equation}
Fr\'echet differentiability at $E$ means that there is a bounded
linear map $\mathrm dH_D(E)$ with
$H_D(E+E')=H_D(E)+\mathrm dH_D(E)E'+o(\|E'\|)$ in $\mathcal H$ as
$E'\to0$. This is the usual derivative of a smooth map from a
Euclidean space into a Hilbert space. The vector $\mathrm dH_D(E)E'$
is the first-order change of the hidden states, as a function of
the context, when the adapters move from $E$ to $E+E'$.

For a finite vocabulary and bounded context length, $\mathcal P_X$
has finite support, so $\mathcal H$ is finite-dimensional, and
$E\mapsto H_D(E)(x)$ is a composition of matrix products, softmax,
normalization layers, and the activation function. If the
activation is twice continuously differentiable (as for SwiGLU or
GELU, though not for ReLU), the assumption holds on every ball for
some finite $K_D$. Its content is therefore the size of $K_D$,
which enters every bound below and which we do not estimate. The
condition is local to the ball $\mathcal B_\rho$; the recurrence
itself may be expansive. Write
\begin{equation}
 J_D=\mathrm dH_D(0),\qquad
 M_1=\|J_D\|_{\mathrm{op}}+K_D\rho .
 \label{eq:app:M1}
\end{equation}
Two consequences of~\eqref{eq:app:derivative_lipschitz} are used
repeatedly. First, applying~\eqref{eq:app:derivative_lipschitz}
with $E'=0$ and the triangle inequality gives, for
$E\in\mathcal B_\rho$,
\begin{equation}
 \|\mathrm dH_D(E)\|_{\mathrm{op}}
 \le\|J_D\|_{\mathrm{op}}+K_D\|E\|\le M_1,
 \label{eq:app:derivative_bound}
\end{equation}
so, by the mean value inequality on the convex set
$\mathcal B_\rho$, $\|H_D(E)-H_D(E')\|_{\mathcal H}\le M_1\|E-E'\|$
for all $E,E'\in\mathcal B_\rho$. Second, the first-order Taylor
remainder is quadratic in the step.

\begin{lemma}[Taylor remainder]
\label{lem:app:taylor}
For $E\in\mathcal B_\rho$, the remainder
$\omega_D(E)=H_D(E)-H_D^0-J_DE$ satisfies
$\|\omega_D(E)\|_{\mathcal H}\le\tfrac12K_D\|E\|^2$.
\end{lemma}
\begin{proof}
The segment $\{tE:0\le t\le1\}$ lies in $\mathcal B_\rho$, where
$H_D$ is differentiable with a Lipschitz, hence continuous,
derivative. By the chain rule, the $\mathcal H$-valued function
$t\mapsto H_D(tE)$ has derivative $\mathrm dH_D(tE)E$, so the
fundamental theorem of calculus gives
\begin{equation*}
 \omega_D(E)=\int_0^1\bigl(\mathrm dH_D(tE)-\mathrm dH_D(0)\bigr)E\,\mathrm dt .
\end{equation*}
By~\eqref{eq:app:derivative_lipschitz}, the integrand has norm at
most $K_D\|tE\|\,\|E\|=K_Dt\|E\|^2$, and
\begin{equation*}
 \int_0^1K_Dt\|E\|^2\,\mathrm dt=\tfrac12K_D\|E\|^2 .
\end{equation*}
\end{proof}

\subsection{The Linearized Compensation Problem}
\label{app:theory:linearization}

Let $\Delta_D=H_T^0-H_D^0\in\mathcal H$ be the final-state gap
between the depth-$T$ and depth-$D$ executions of the frozen
backbone. If we replace $H_D$ by its linearization $H_D^0+J_DE$ at
$E=0$, closing the gap means solving $J_DE\approx\Delta_D$ for $E$.
This subsection describes what $J_D$ contains, solves the linear
problem exactly, and then accounts for the rank constraint.

\paragraph{What the Jacobian contains.}
To see what $J_D$ measures, fix a context $x$ and unroll the
depth-$D$ execution over its stack calls,
\begin{equation}
\begin{split}
 h_r&=F_r(h_{r-1};E),\qquad r=1,\ldots,N_D,\\
 H_D(E)(x)&=\nu(h_{N_D}),
\end{split}
 \label{eq:app:unroll}
\end{equation}
where $h_0$ is the adapter-independent embedding of $x$, $F_r$ is
the $r$-th stack call (for HRM-Text, the low-level or high-level
stack depending on its position in the cycle), and $\nu$ applies
the final normalization and selects the prediction position. The
state $h_r$ is the hidden representation of the \emph{whole} prefix
$x$ after call $r$, not only of its last position, because
attention in call $r+1$ reads keys and values computed from every
position of $h_r$.
For HRM-Text, $h_r$ consists of the high- and low-level states $(z_H,z_L)$ at every position.
Along the frozen trajectory
$h_r^0=F_r(h_{r-1}^0;0)$, let $\mathsf A_r=\partial_hF_r(h_{r-1}^0;0)$
be the derivative of call $r$ with respect to its incoming state and
$\mathsf B_r=\partial_EF_r(h_{r-1}^0;0)$ its derivative with respect
to the adapters. The chain rule gives, pointwise in $x$ and hence
(under Assumption~\ref{ass:theory:smooth}) as an identity in
$\mathcal H$,
\begin{equation}
 (J_DE)(x)=\mathrm d\nu(h_{N_D}^0)
  \sum_{r=1}^{N_D}
  \mathsf A_{N_D}\cdots\mathsf A_{r+1}\,\mathsf B_rE,
 \label{eq:app:jacobian_chain}
\end{equation}
where the empty product (for $r=N_D$) is the identity. The term for
call $r$ is the first-order effect of the adapters used in that
call, propagated through all subsequent calls. A site whose matrix
is reused in several calls contributes once for each call in which
it appears, through the corresponding $\mathsf B_rE$, and a call
without adapters has $\mathsf B_r=0$. Thus $J_D$ encodes both the
local effect of each adapter and the way the recurrence propagates
it. The proofs use only that $J_D$ is a linear map from the
finite-dimensional space $\mathcal E_D$ to $\mathcal H$; the
explicit form~\eqref{eq:app:jacobian_chain} is for interpretation.

\paragraph{The exact linearized correction.}
The next lemma solves the linearized problem $J_DE\approx\Delta_D$
and identifies the part of the gap that no adapter can reach to
first order.

\begin{lemma}[Minimum-norm linearized correction]
\label{lem:app:least_squares}
Let $J_D^\dagger:\mathcal H\to\mathcal E_D$ be the Moore--Penrose
pseudoinverse of $J_D$, and set, as in Section~\ref{sec:theory},
\begin{equation}
 C_D=J_D^\dagger\Delta_D,\qquad u_D=\Delta_D-J_DC_D .
 \label{eq:app:least_squares}
\end{equation}
Then $C_D$ minimizes $\|J_DE-\Delta_D\|_{\mathcal H}$ over
$E\in\mathcal E_D$ and has the smallest norm among all minimizers;
$J_DC_D$ is the orthogonal projection of $\Delta_D$ onto
$\operatorname{range}(J_D)$; and the residual $u_D$ is orthogonal to
$\operatorname{range}(J_D)$, so that
$\|\Delta_D\|_{\mathcal H}^2=\|J_DC_D\|_{\mathcal H}^2+\|u_D\|_{\mathcal H}^2$.
\end{lemma}
\begin{proof}
Because $\mathcal E_D$ is finite-dimensional, $J_D$ has finite rank
$m_J$ and a singular value decomposition
$J_DE=\sum_{i=1}^{m_J}\sigma_i(J_D)\langle w_i,E\rangle v_i$ with
$\sigma_1(J_D)\ge\cdots\ge\sigma_{m_J}(J_D)>0$, orthonormal
$w_1,\ldots,w_{m_J}\in\mathcal E_D$, and orthonormal
$v_1,\ldots,v_{m_J}\in\mathcal H$. (If $J_D=0$, then $m_J=0$,
$C_D=0$, and $u_D=\Delta_D$; all claims are trivial.) The
pseudoinverse is
$J_D^\dagger U=\sum_i\sigma_i(J_D)^{-1}\langle v_i,U\rangle_{\mathcal H}w_i$.
Hence $J_DC_D=\sum_i\langle v_i,\Delta_D\rangle_{\mathcal H}v_i$ is
the orthogonal projection of $\Delta_D$ onto
$\operatorname{range}(J_D)=\operatorname{span}\{v_1,\ldots,v_{m_J}\}$,
which is closed because it is finite-dimensional. The residual
$u_D$ is the component of $\Delta_D$ orthogonal to this range, and
the Pythagorean identity follows. For any $E\in\mathcal E_D$,
$J_DE-\Delta_D=J_D(E-C_D)-u_D$ with
$J_D(E-C_D)\in\operatorname{range}(J_D)$ orthogonal to $u_D$, so
\begin{equation*}
 \|J_DE-\Delta_D\|_{\mathcal H}^2
 =\|J_D(E-C_D)\|_{\mathcal H}^2+\|u_D\|_{\mathcal H}^2
 \ge\|u_D\|_{\mathcal H}^2,
\end{equation*}
with equality exactly when $E-C_D\in\ker J_D$. From the singular
value decomposition,
$\ker J_D=\{E:\langle w_i,E\rangle=0\text{ for all }i\}$ is the
orthogonal complement of $\operatorname{span}\{w_1,\ldots,w_{m_J}\}$,
which contains $C_D$. Hence every minimizer has the form $C_D+K$
with $K\perp C_D$, and $\|C_D+K\|^2=\|C_D\|^2+\|K\|^2\ge\|C_D\|^2$,
so $C_D$ is the minimizer of smallest norm.
\end{proof}

One feature of $C_D$ matters later. If $J_D$ has small nonzero
singular values, $\|C_D\|$ can be large; a large $\|C_{D,k}\|$ then
limits the admissible step $\eta$ in the theorems and, with it, the
guaranteed gain.

\paragraph{Imposing the rank constraint.}
The correction $C_D$ is in general full rank; we truncate it site by
site and measure what the truncation costs. For each site $s$, let
$C_{D,s}=U_s\Sigma_sV_s^\top$ be a singular value decomposition,
with singular values $\sigma_1(C_{D,s})\ge\sigma_2(C_{D,s})\ge\cdots\ge0$
on the diagonal of $\Sigma_s$, where we set $\sigma_j(C_{D,s})=0$
for $j>\min(d_s^{\mathrm{in}},d_s^{\mathrm{out}})$. The rank-$k$
truncation keeps the $k$ leading singular values and vectors:
\begin{equation}
\begin{split}
 C_{D,k,s}&=U_{s,k}\Sigma_{s,k}V_{s,k}^\top,\\
 C_{D,k}&=(C_{D,k,s})_{s\in\mathcal S_D},
\end{split}
 \label{eq:app:truncation}
\end{equation}
where $U_{s,k}$ and $V_{s,k}$ consist of the first $k$ columns of
$U_s$ and $V_s$ and
$\Sigma_{s,k}=\operatorname{diag}(\sigma_1(C_{D,s}),\ldots,\sigma_k(C_{D,s}))$
(any choice of singular vectors when singular values tie; nothing
below depends on it). Thus $C_{D,k}\in\mathcal E_{D,k}$. Because the
singular vectors are orthonormal, the truncation error is
\begin{equation}
 \|C_D-C_{D,k}\|^2
 =\sum_{s\in\mathcal S_D}\sum_{j>k}\sigma_j(C_{D,s})^2
 =\tau_{D,k}^2 ,
 \label{eq:app:eym}
\end{equation}
and by the Eckart--Young--Mirsky
theorem~\cite{eckart1936approximation,mirsky1960symmetric}, no
other element of $\mathcal E_{D,k}$ is closer to $C_D$ in the
norm~\eqref{eq:app:parameter_space}, because that norm is a sum
over sites and the truncation is optimal at every site. The tail
$\tau_{D,k}$ is nonincreasing in $k$ and equals zero once
$k\ge\max_s\operatorname{rank}(C_{D,s})$.

\begin{lemma}[Linearized residual after truncation]
\label{lem:app:linearized_residual}
With $e_{D,k}^2=\|u_D\|_{\mathcal H}^2+\|J_D\|_{\mathrm{op}}^2\,\tau_{D,k}^2$
as in~\eqref{eq:theory:residuals},
\begin{equation}
\begin{split}
 \|\Delta_D-J_DC_{D,k}\|_{\mathcal H}^2
 &=\|u_D\|_{\mathcal H}^2+\|J_D(C_D-C_{D,k})\|_{\mathcal H}^2\\
 &\le e_{D,k}^2 .
\end{split}
 \label{eq:app:linearized_residual}
\end{equation}
\end{lemma}
\begin{proof}
Write $\Delta_D-J_DC_{D,k}=u_D+J_D(C_D-C_{D,k})$. The second term
lies in $\operatorname{range}(J_D)$, to which $u_D$ is orthogonal by
Lemma~\ref{lem:app:least_squares}, so the Pythagorean identity gives
the equality. The inequality uses
$\|J_D(C_D-C_{D,k})\|_{\mathcal H}\le\|J_D\|_{\mathrm{op}}\|C_D-C_{D,k}\|$
and~\eqref{eq:app:eym}.
\end{proof}

\begin{remark}[Parameter-space versus hidden-state error]
\label{rem:app:weighted}
The truncation $C_{D,k}$ is optimal for the parameter-space error
$\|C_D-C_{D,k}\|$, but the quantity that enters the bound is the
hidden-state error $\|J_D(C_D-C_{D,k})\|_{\mathcal H}$, which weights
directions of $\mathcal E_D$ differently. A rank-$k$ configuration
chosen with this weighting in mind could have a smaller hidden-state
error, so $e_{D,k}$ is an upper bound, not the smallest achievable
rank-$k$ residual. Since $e_{D,k}$ enters the proofs only through
Lemma~\ref{lem:app:linearized_residual}, both theorems hold with
the exact residual $\|\Delta_D-J_DC_{D,k}\|_{\mathcal H}$ in place
of $e_{D,k}$.
\end{remark}

\subsection{The Compensation Bound (Theorem~\ref{thm:theory:approximation})}
\label{app:theory:approximation}

\begin{proof}[Proof of Theorem~\ref{thm:theory:approximation}]
Let $0\le\eta\le1$ with $\eta\|C_{D,k}\|\le\rho$, and set
$E_\eta=\eta C_{D,k}$, which lies in $\mathcal B_\rho$. By the
definition of the Taylor remainder in Lemma~\ref{lem:app:taylor},
\begin{equation*}
\begin{split}
 H_D(E_\eta)-H_T^0
 &=H_D^0+\eta J_DC_{D,k}+\omega_D(E_\eta)-H_T^0\\
 &=-\bigl(\Delta_D-\eta J_DC_{D,k}\bigr)+\omega_D(E_\eta).
\end{split}
\end{equation*}
The linear part is a convex combination of the uncorrected gap and
the gap left by the full truncated correction,
\begin{equation*}
 \Delta_D-\eta J_DC_{D,k}
 =(1-\eta)\Delta_D+\eta\bigl(\Delta_D-J_DC_{D,k}\bigr),
\end{equation*}
so the triangle inequality, Lemma~\ref{lem:app:linearized_residual},
and Lemma~\ref{lem:app:taylor} give
\begin{equation}
\begin{split}
 &\|H_D(E_\eta)-H_T^0\|_{\mathcal H}\\
 &\quad\le(1-\eta)\|\Delta_D\|_{\mathcal H}
   +\eta\|\Delta_D-J_DC_{D,k}\|_{\mathcal H}\\
 &\qquad+\|\omega_D(E_\eta)\|_{\mathcal H}\\
 &\quad\le(1-\eta)\|\Delta_D\|_{\mathcal H}
   +\eta\,e_{D,k}
   +\tfrac12K_D\eta^2\|C_{D,k}\|^2 .
\end{split}
 \label{eq:app:compensation_bound}
\end{equation}
Here $1-\eta\ge0$ because $\eta\le1$. This
is~\eqref{eq:theory:approximation}.

For the second statement, rewrite the right-hand side
of~\eqref{eq:app:compensation_bound} as
\begin{equation*}
 \|\Delta_D\|_{\mathcal H}
 -\eta\Bigl(\|\Delta_D\|_{\mathcal H}-e_{D,k}
   -\tfrac12K_D\eta\|C_{D,k}\|^2\Bigr).
\end{equation*}
Suppose $e_{D,k}<\|\Delta_D\|_{\mathcal H}$. For $\eta>0$, the
bracket is positive exactly when
$K_D\eta\|C_{D,k}\|^2<2(\|\Delta_D\|_{\mathcal H}-e_{D,k})$, which is
the range stated in the theorem (every $\eta>0$ if $K_D=0$). For
every admissible $\eta$ in this range, the right-hand side
of~\eqref{eq:app:compensation_bound} is therefore strictly less
than $\|\Delta_D\|_{\mathcal H}=\|H_D^0-H_T^0\|_{\mathcal H}$, that
is, the adapted depth-$D$ execution is strictly closer to the
reference execution than the frozen backbone at depth $D$ is. Such
$\eta$ exist. If $C_{D,k}$ were $0$,
Lemma~\ref{lem:app:linearized_residual} would give
$\|\Delta_D\|_{\mathcal H}\le e_{D,k}$; hence $C_{D,k}\ne0$, and the
admissibility constraint $\eta\le\min\{1,\rho/\|C_{D,k}\|\}$ leaves
a nonempty range of positive $\eta$.
\end{proof}

For \(K_D>0\), minimizing the right-hand side of~\eqref{eq:app:compensation_bound}
over $\eta$ shows what the theorem can guarantee at best: when the
minimizer $\eta^*=(\|\Delta_D\|_{\mathcal H}-e_{D,k})/(K_D\|C_{D,k}\|^2)$
is admissible, the gap shrinks by at least
$(\|\Delta_D\|_{\mathcal H}-e_{D,k})^2/(2K_D\|C_{D,k}\|^2)$. This
guaranteed reduction is small when $\|C_{D,k}\|$ is large. 

\paragraph{Realizing $E_\eta$ with LoRA factors.}
The configuration $E_\eta=\eta C_{D,k}$ has rank at most $k$ at every
site, so it is an admissible rank-$k$ adapter. Explicitly, assuming
as in practice that $\alpha>0$ and
$k\le\min(d_s^{\mathrm{in}},d_s^{\mathrm{out}})$, take the factors
$U_{s,k}$, $\Sigma_{s,k}$, and $V_{s,k}$ of~\eqref{eq:app:truncation}
and set
\begin{equation}
 B_s=\sqrt{\eta/\kappa}\,U_{s,k}\Sigma_{s,k}^{1/2},\qquad
 A_s=\sqrt{\eta/\kappa}\,\Sigma_{s,k}^{1/2}V_{s,k}^\top .
 \label{eq:app:factors}
\end{equation}
Then $\kappa B_sA_s=\eta U_{s,k}\Sigma_{s,k}V_{s,k}^\top=\eta C_{D,k,s}$
at every site, and because $U_{s,k}$ and $V_{s,k}$ have orthonormal
columns, the factors have size
\begin{equation}
 \|A_s\|_{\mathrm F}^2+\|B_s\|_{\mathrm F}^2
 =\frac{2\eta}{\kappa}\operatorname{tr}\Sigma_{s,k}
 =\frac{2\eta}{\kappa}\sum_{j\le k}\sigma_j(C_{D,s}).
 \label{eq:app:factor_size}
\end{equation}
Appendix~\ref{app:theory:generalization} restricts all factors
jointly to a ball of radius $R_\phi$; summing~\eqref{eq:app:factor_size}
over sites, $E_\eta$ lies in that ball as soon as
$R_\phi^2\ge(2\eta/\kappa)\sum_{s\in\mathcal S_D}\sum_{j\le k}\sigma_j(C_{D,s})$.
The backbone and the depth configuration are unchanged.

\subsection{Cross-Entropy and the Loss Improvement (Theorem~\ref{thm:theory:improvement})}
\label{app:theory:risk}

Recall from~\eqref{eq:theory:risk} the expected cross-entropy of a
hidden-state map, the risk of the adapted depth-$D$ model, and the
loss advantage of the reference execution,
\begin{equation*}
\begin{split}
 \mathcal L(U)&=\mathbb E_{(x,y)\sim\mathcal P}\,
 \ell_{\mathrm{CE}}(WU(x)+b,y),\\
 \mathcal R_D(E)&=\mathcal L(H_D(E)),\qquad
 \Gamma_D=\mathcal L(H_D^0)-\mathcal L(H_T^0),
\end{split}
\end{equation*}
where $\ell_{\mathrm{CE}}(z,y)=\log\sum_{j=1}^V\exp(z_j)-z_y$ for
logits $z\in\mathbb R^V$. Here $\mathcal L$ acts on hidden-state maps
$U\in\mathcal H$ and $\mathcal R_D$ on adapter configurations
$E\in\mathcal E_D$; the two are linked by $H_D$. We also use
$q_D=\nabla\mathcal L(H_D^0)$ and
$\mu_{D,k}=\Gamma_D-\|q_D\|_{\mathcal H}\,e_{D,k}$ from
Section~\ref{sec:theory}.

\paragraph{Geometry of the loss.}
Because the readout is affine, the loss is a convex and smooth
function of the hidden-state map; this paragraph records the facts
we need. For $U\in\mathcal H$, let
$p_U(x)=\operatorname{softmax}(WU(x)+b)$ be the predicted next-token
distribution and $\pi(x)=\mathbb P_{\mathcal P}(y=\cdot\mid x)\in\mathbb R^V$
the conditional distribution of the supervised token. Define
\begin{equation}
 Q(U)(x)=W^\top\bigl(p_U(x)-\pi(x)\bigr).
 \label{eq:app:ce_gradient}
\end{equation}
Convexity makes the direction toward a lower-loss reference a descent direction in hidden-state space. Sufficiently accurate linearized compensation preserves this property.

\begin{lemma}[Convexity and smoothness of the cross-entropy functional]
\label{lem:app:ce}
The functional $\mathcal L$ is finite on $\mathcal H$, convex, and
Fr\'echet differentiable with gradient
$\nabla\mathcal L(U)=Q(U)\in\mathcal H$. Moreover, for all
$U,U'\in\mathcal H$,
\begin{gather}
\begin{split}
 0&\le\mathcal L(U')-\mathcal L(U)-\langle Q(U),U'-U\rangle_{\mathcal H}\\
 &\le\tfrac12\|W\|_{\mathrm{op}}^2\|U'-U\|_{\mathcal H}^2,
\end{split}
 \label{eq:app:ce_bregman}\\
\begin{split}
 \|Q(U)\|_{\mathcal H}&\le\sqrt2\,\|W\|_{\mathrm{op}},\\
 \|Q(U)-Q(U')\|_{\mathcal H}
 &\le\|W\|_{\mathrm{op}}^2\|U-U'\|_{\mathcal H}.
\end{split}
 \label{eq:app:ce_gradient_bounds}
\end{gather}
\end{lemma}
\begin{proof}
In this proof, $\langle\cdot,\cdot\rangle$ without a subscript
denotes the Euclidean inner product. We use three standard facts
about $\ell_{\mathrm{CE}}(\cdot,y)$ as a function of the logits.
First, its gradient is $\nabla_z\ell_{\mathrm{CE}}(z,y)=p(z)-e_y$,
where $p(z)=\operatorname{softmax}(z)$ and $e_y\in\mathbb R^V$ is the
one-hot vector of $y$, and its Hessian is
$\operatorname{diag}(p(z))-p(z)p(z)^\top$, which satisfies
$0\preceq\operatorname{diag}(p)-pp^\top\preceq I$ because
$v^\top(\operatorname{diag}(p)-pp^\top)v
=\sum_jp_jv_j^2-(\sum_jp_jv_j)^2$ lies in $[0,\|v\|_2^2]$ by
Jensen's inequality and $p_j\le1$. Hence $\ell_{\mathrm{CE}}(\cdot,y)$
is convex with $1$-Lipschitz gradient, and for all $z,z'$,
\begin{equation}
\begin{split}
 0&\le\ell_{\mathrm{CE}}(z',y)-\ell_{\mathrm{CE}}(z,y)
 -\langle p(z)-e_y,z'-z\rangle\\
 &\le\tfrac12\|z'-z\|_2^2 .
\end{split}
 \label{eq:app:ce_pointwise}
\end{equation}
Second, $0\le\ell_{\mathrm{CE}}(z,y)\le\log V+2\|z\|_\infty$,
because $z_y\le\log\sum_j\exp(z_j)\le\log V+\max_jz_j$. Third, for
any two probability vectors $p,\pi\in\mathbb R^V$,
$\|p-\pi\|_2^2\le\|p-\pi\|_1\|p-\pi\|_\infty\le2$.

\emph{Finiteness.} With $z=WU(x)+b$, the second fact gives
$\ell_{\mathrm{CE}}(z,y)\le\log V+2\|b\|_2+2\|W\|_{\mathrm{op}}\|U(x)\|_2$,
whose expectation is finite because
$\mathbb E\|U(x)\|_2\le\|U\|_{\mathcal H}<\infty$.

\emph{Bounds~\eqref{eq:app:ce_gradient_bounds}.} Pointwise,
$\|Q(U)(x)\|_2\le\|W\|_{\mathrm{op}}\|p_U(x)-\pi(x)\|_2
\le\sqrt2\,\|W\|_{\mathrm{op}}$ by the third fact; squaring and
averaging over $x$ gives the first bound and shows
$Q(U)\in\mathcal H$. For the Lipschitz bound, the softmax map is
$1$-Lipschitz because its Jacobian $\operatorname{diag}(p)-pp^\top$
has operator norm at most one, so
\begin{equation*}
\begin{split}
 &\|Q(U)(x)-Q(U')(x)\|_2\\
 &\quad\le\|W\|_{\mathrm{op}}\|p_U(x)-p_{U'}(x)\|_2\\
 &\quad\le\|W\|_{\mathrm{op}}\|W(U(x)-U'(x))\|_2\\
 &\quad\le\|W\|_{\mathrm{op}}^2\|U(x)-U'(x)\|_2 ;
\end{split}
\end{equation*}
square and average over $x$.

\emph{Inequality~\eqref{eq:app:ce_bregman}.}
Apply~\eqref{eq:app:ce_pointwise} with $z=WU(x)+b$ and
$z'=WU'(x)+b$, for which
$\langle p(z)-e_y,z'-z\rangle
=\langle W^\top(p_U(x)-e_y),U'(x)-U(x)\rangle$ and
$\|z'-z\|_2\le\|W\|_{\mathrm{op}}\|U'(x)-U(x)\|_2$, and take the
expectation over $(x,y)\sim\mathcal P$. Conditioning on $x$ replaces
$e_y$ by $\mathbb E[e_y\mid x]=\pi(x)$, which turns the middle term
into $\langle Q(U),U'-U\rangle_{\mathcal H}$; all terms are
integrable by the bounds above. The left inequality
in~\eqref{eq:app:ce_bregman} says that $Q(U)$ is a subgradient of
$\mathcal L$ at $U$, so $\mathcal L$ is convex; the right inequality
says that the first-order remainder is
$O(\|U'-U\|_{\mathcal H}^2)$, so $\mathcal L$ is Fr\'echet
differentiable with gradient $Q(U)$.
\end{proof}

The lemma yields the two facts used in Section~\ref{sec:theory}.
With $q_D=Q(H_D^0)=\nabla\mathcal L(H_D^0)$, the left inequality
of~\eqref{eq:app:ce_bregman} with $U=H_D^0$ and $U'=H_T^0$ reads
\begin{equation}
 \langle q_D,\Delta_D\rangle_{\mathcal H}
 \le\mathcal L(H_T^0)-\mathcal L(H_D^0)=-\Gamma_D,
 \label{eq:app:convexity_gap}
\end{equation}
and the Cauchy--Schwarz inequality then gives
\begin{equation}
 \Gamma_D\le\|q_D\|_{\mathcal H}\|\Delta_D\|_{\mathcal H}.
 \label{eq:app:gamma_bound}
\end{equation}
Two comments on the quantities involved. First, $\|q_D\|_{\mathcal H}$
has an estimable upper bound: since
$q_D(x)=\mathbb E[W^\top(p_{H_D^0}(x)-e_y)\mid x]$, Jensen's
inequality gives
$\|q_D\|_{\mathcal H}^2\le\mathbb E_{(x,y)\sim\mathcal P}
\|W^\top(p_{H_D^0}(x)-e_y)\|_2^2$, the mean squared gradient of the
token loss with respect to the final hidden state. Second, when
$\Gamma_D>0$, so that $\|q_D\|_{\mathcal H}\|\Delta_D\|_{\mathcal H}>0$
by~\eqref{eq:app:gamma_bound}, dividing by this product shows that
the condition $\mu_{D,k}>0$ of Theorem~\ref{thm:theory:improvement}
reads
\begin{equation}
 \frac{e_{D,k}}{\|\Delta_D\|_{\mathcal H}}
 <\frac{\Gamma_D}{\|q_D\|_{\mathcal H}\|\Delta_D\|_{\mathcal H}}\le1 :
 \label{eq:app:relative_condition}
\end{equation}
the linearized rank-$k$ correction must close the gap to within
this normalized loss advantage, and since $e_{D,k}\ge\|u_D\|_{\mathcal H}$, so
must the inaccessible part alone.

\paragraph{Smoothness of the risk in the adapter.}
Composing $\mathcal L$ with $H_D$ gives a loss on adapter space that
is not convex but has a Lipschitz gradient; we compute the constant.

\begin{lemma}[Gradient and smoothness of $\mathcal R_D$]
\label{lem:app:risk_smooth}
Under Assumption~\ref{ass:theory:smooth}, $\mathcal R_D$ is
differentiable on $\mathcal B_\rho$ with gradient
\begin{equation}
 \nabla\mathcal R_D(E)=\mathrm dH_D(E)^{*}\,Q(H_D(E))\in\mathcal E_D,
 \label{eq:app:risk_gradient}
\end{equation}
where $\mathrm dH_D(E)^{*}:\mathcal H\to\mathcal E_D$ is the adjoint
of $\mathrm dH_D(E)$, defined by
$\langle\mathrm dH_D(E)^{*}U,E'\rangle
=\langle U,\mathrm dH_D(E)E'\rangle_{\mathcal H}$. The gradient is
Lipschitz on $\mathcal B_\rho$:
\begin{equation}
 \|\nabla\mathcal R_D(E)-\nabla\mathcal R_D(E')\|
 \le\beta_D\|E-E'\|,
 \label{eq:app:risk_smoothness}
\end{equation}
where, with $M_1=\|J_D\|_{\mathrm{op}}+K_D\rho$ from~\eqref{eq:app:M1},
\begin{equation}
 \beta_D=\|W\|_{\mathrm{op}}^2M_1^2+\sqrt2\,\|W\|_{\mathrm{op}}K_D .
 \label{eq:app:beta}
\end{equation}
\end{lemma}
\begin{proof}
Formula~\eqref{eq:app:risk_gradient} is the chain rule for
$\mathcal R_D=\mathcal L\circ H_D$: both maps are Fr\'echet
differentiable (Lemma~\ref{lem:app:ce} and
Assumption~\ref{ass:theory:smooth}), so
\begin{equation*}
\begin{split}
 \mathrm d\mathcal R_D(E)E'
 &=\langle Q(H_D(E)),\mathrm dH_D(E)E'\rangle_{\mathcal H}\\
 &=\langle\mathrm dH_D(E)^{*}Q(H_D(E)),E'\rangle .
\end{split}
\end{equation*}
For the Lipschitz bound, fix $E,E'\in\mathcal B_\rho$, abbreviate
$Q_E=Q(H_D(E))$ and $Q_{E'}=Q(H_D(E'))$, and add and subtract
$\mathrm dH_D(E)^{*}Q_{E'}$:
\begin{equation*}
\begin{split}
 &\nabla\mathcal R_D(E)-\nabla\mathcal R_D(E')\\
 &\quad=\mathrm dH_D(E)^{*}(Q_E-Q_{E'})\\
 &\qquad+\bigl(\mathrm dH_D(E)^{*}-\mathrm dH_D(E')^{*}\bigr)Q_{E'} .
\end{split}
\end{equation*}
An adjoint has the same operator norm as the map itself. For the
first term, $\|\mathrm dH_D(E)\|_{\mathrm{op}}\le M_1$
by~\eqref{eq:app:derivative_bound}, and
\begin{equation*}
\begin{split}
 \|Q_E-Q_{E'}\|_{\mathcal H}
 &\le\|W\|_{\mathrm{op}}^2\|H_D(E)-H_D(E')\|_{\mathcal H}\\
 &\le\|W\|_{\mathrm{op}}^2M_1\|E-E'\|
\end{split}
\end{equation*}
by~\eqref{eq:app:ce_gradient_bounds} and the $M_1$-Lipschitz bound on
$H_D$; together, the first term has norm at most
$\|W\|_{\mathrm{op}}^2M_1^2\|E-E'\|$. For the second term,
$\|\mathrm dH_D(E)-\mathrm dH_D(E')\|_{\mathrm{op}}\le K_D\|E-E'\|$
by~\eqref{eq:app:derivative_lipschitz} and
$\|Q_{E'}\|_{\mathcal H}\le\sqrt2\,\|W\|_{\mathrm{op}}$
by~\eqref{eq:app:ce_gradient_bounds}, so its norm is at most
$\sqrt2\,\|W\|_{\mathrm{op}}K_D\|E-E'\|$. Adding the two bounds gives
$\beta_D$.
\end{proof}

A Lipschitz gradient controls how far a function can deviate from
its linearization; the standard descent lemma makes this
quantitative, and we state it in the form we use.

\begin{lemma}[Descent inequality]
\label{lem:app:descent}
If $\mathcal R_D$ has a $\beta_D$-Lipschitz gradient on
$\mathcal B_\rho$, then for every $E\in\mathcal B_\rho$,
\begin{equation}
 \mathcal R_D(E)\le\mathcal R_D(0)+\langle\nabla\mathcal R_D(0),E\rangle
 +\tfrac12\beta_D\|E\|^2 .
 \label{eq:app:descent}
\end{equation}
\end{lemma}
\begin{proof}
The segment $\{tE:0\le t\le1\}$ lies in $\mathcal B_\rho$, and
$t\mapsto\mathcal R_D(tE)$ has derivative
$\langle\nabla\mathcal R_D(tE),E\rangle$. Hence
\begin{equation*}
\begin{split}
 &\mathcal R_D(E)-\mathcal R_D(0)-\langle\nabla\mathcal R_D(0),E\rangle\\
 &\quad=\int_0^1\langle\nabla\mathcal R_D(tE)-\nabla\mathcal R_D(0),E\rangle\,\mathrm dt\\
 &\quad\le\int_0^1\beta_D\|tE\|\,\|E\|\,\mathrm dt
  =\tfrac12\beta_D\|E\|^2,
\end{split}
\end{equation*}
where the inequality is Cauchy--Schwarz followed by the Lipschitz
bound on the gradient.
\end{proof}

\begin{proof}[Proof of Theorem~\ref{thm:theory:improvement}]
The smoothness claim is Lemma~\ref{lem:app:risk_smooth}. Let
$0\le\eta\le1$ with $\eta\|C_{D,k}\|\le\rho$, and set
$E_\eta=\eta C_{D,k}\in\mathcal B_\rho$.

\emph{Step 1: the slope of the risk along $C_{D,k}$.}
By~\eqref{eq:app:risk_gradient} at $E=0$, with $q_D=Q(H_D^0)$ and
$J_D=\mathrm dH_D(0)$,
\begin{equation}
\begin{split}
 &\langle\nabla\mathcal R_D(0),C_{D,k}\rangle
 =\langle q_D,J_DC_{D,k}\rangle_{\mathcal H}\\
 &\quad=\langle q_D,\Delta_D\rangle_{\mathcal H}
   -\langle q_D,\Delta_D-J_DC_{D,k}\rangle_{\mathcal H}\\
 &\quad\le-\Gamma_D+\|q_D\|_{\mathcal H}
   \|\Delta_D-J_DC_{D,k}\|_{\mathcal H}\\
 &\quad\le-\Gamma_D+\|q_D\|_{\mathcal H}\,e_{D,k}
  =-\mu_{D,k},
\end{split}
\label{eq:app:loss_direction}
\end{equation}
where the first inequality uses~\eqref{eq:app:convexity_gap} for the
first inner product and Cauchy--Schwarz for the second, and the last
inequality is Lemma~\ref{lem:app:linearized_residual}.

\emph{Step 2: the descent inequality.} Apply
Lemma~\ref{lem:app:descent} to $E=E_\eta=\eta C_{D,k}$ and
use~\eqref{eq:app:loss_direction}:
\begin{equation}
\begin{split}
 &\mathcal R_D(E_\eta)-\mathcal R_D(0)\\
 &\quad\le\eta\langle\nabla\mathcal R_D(0),C_{D,k}\rangle
   +\tfrac12\beta_D\eta^2\|C_{D,k}\|^2\\
 &\quad\le-\eta\,\mu_{D,k}+\tfrac12\beta_D\eta^2\|C_{D,k}\|^2
  =-b_{D,k}(\eta).
\end{split}
\label{eq:app:comparator_improvement}
\end{equation}
This is~\eqref{eq:theory:improvement}. The smoothness constant
$\beta_D$ enters only through the quadratic term of the descent
inequality, which accounts for the curvature of the risk along the
segment from $0$ to $E_\eta$.

\emph{Step 3: strict improvement.} Because
$b_{D,k}(\eta)=\eta\bigl(\mu_{D,k}-\tfrac12\beta_D\eta\|C_{D,k}\|^2\bigr)$,
it is positive for $\eta>0$ exactly when
$\beta_D\eta\|C_{D,k}\|^2<2\mu_{D,k}$, which is the range stated in
the theorem. If $\mu_{D,k}>0$, then $C_{D,k}\ne0$, because
$C_{D,k}=0$ would make the left-hand side
of~\eqref{eq:app:loss_direction} vanish and give $0\le-\mu_{D,k}$.
As in the proof of Theorem~\ref{thm:theory:approximation},
admissible $\eta>0$ in this range therefore exist, and for every
such $\eta$, $\mathcal R_D(E_\eta)<\mathcal R_D(0)$.
\end{proof}

\begin{remark}[Exact slope]
\label{rem:app:slope}
The proof uses only the slope
$s_{D,k}=-\langle q_D,J_DC_{D,k}\rangle_{\mathcal H}$ of the risk
along $C_{D,k}$: inequality~\eqref{eq:app:comparator_improvement}
holds with $\mu_{D,k}$ replaced by $s_{D,k}\ge\mu_{D,k}$, and whenever $s_{D,k}>0$, $E_\eta$ lowers the risk for all sufficiently small admissible \(\eta>0\). The weaker quantity
$\mu_{D,k}$ is used because it isolates the loss advantage
$\Gamma_D$ of the reference execution.
\end{remark}

\begin{remark}[The loss hypothesis implies the approximation hypothesis]
\label{rem:app:same_step}
The hypothesis $\mu_{D,k}>0$ of Theorem~\ref{thm:theory:improvement}
is stronger than the hypothesis $e_{D,k}<\|\Delta_D\|_{\mathcal H}$
of Theorem~\ref{thm:theory:approximation}. Indeed, if $\mu_{D,k}>0$,
then $\Gamma_D>\|q_D\|_{\mathcal H}\,e_{D,k}\ge0$, so
$\|q_D\|_{\mathcal H}>0$ by~\eqref{eq:app:gamma_bound}. Dividing
$\|q_D\|_{\mathcal H}\,e_{D,k}<\Gamma_D
\le\|q_D\|_{\mathcal H}\|\Delta_D\|_{\mathcal H}$ by
$\|q_D\|_{\mathcal H}$ gives $e_{D,k}<\|\Delta_D\|_{\mathcal H}$.
Consequently, when $\mu_{D,k}>0$, every $\eta$ in the intersection
of the two ranges makes the adapted depth-$D$ model both lower in
loss and closer to the reference execution.
\end{remark}

\paragraph{How large a rank is needed.}
The condition $\mu_{D,k}>0$ depends on the rank only through
$\tau_{D,k}$, and it can be rewritten as a threshold on the spectral
tail of $C_D$.

\begin{corollary}[Rank threshold]
\label{cor:app:rank}
Suppose $\Gamma_D>\|q_D\|_{\mathcal H}\|u_D\|_{\mathcal H}$, which is
the condition $\mu_{D,k}>0$ in the absence of a rank constraint
(that is, with $\tau_{D,k}=0$). Then $\mu_{D,k}>0$ if and only if
\begin{equation}
 \|q_D\|_{\mathcal H}^2\|J_D\|_{\mathrm{op}}^2\,\tau_{D,k}^2
 <\Gamma_D^2-\|q_D\|_{\mathcal H}^2\|u_D\|_{\mathcal H}^2 .
 \label{eq:app:rank_criterion}
\end{equation}
Since $\tau_{D,k}$ is nonincreasing in $k$, the ranks for which
Theorem~\ref{thm:theory:improvement} applies form an interval
$[k_D,\infty)$, where $k_D$ is the smallest $k$
satisfying~\eqref{eq:app:rank_criterion}.
\end{corollary}
\begin{proof}
By definition, $\mu_{D,k}>0$ means
$\|q_D\|_{\mathcal H}\,e_{D,k}<\Gamma_D$. Under the hypothesis,
$\Gamma_D>0$, so both sides are nonnegative and squaring preserves
the equivalence:
$\|q_D\|_{\mathcal H}^2(\|u_D\|_{\mathcal H}^2
+\|J_D\|_{\mathrm{op}}^2\tau_{D,k}^2)<\Gamma_D^2$. Rearranging
gives~\eqref{eq:app:rank_criterion}, whose right-hand side is
positive by the hypothesis, so the criterion holds for all
$k\ge\max_s\operatorname{rank}(C_{D,s})$ and the set of admissible
ranks is a nonempty interval.
\end{proof}
The corollary separates two sources of error: the inaccessible part
$\|u_D\|_{\mathcal H}$ of the gap, which no rank can remove, and the
spectral tail $\tau_{D,k}$, which a larger rank shrinks. In words,
the discarded singular values of $C_D$, amplified by
$\|J_D\|_{\mathrm{op}}$ and $\|q_D\|_{\mathcal H}$, must not use up
the margin that $\Gamma_D$ leaves over the inaccessible part.
Rapid decay of the singular values of $C_D$ can yield a small rank
threshold $k_D$; in general, $k_D$ may be as large as
$\max_{s\in S_D}\operatorname{rank}(C_{D,s})$.
Two qualifications. First, the optimization and generalization
terms in~\eqref{eq:theory:trained} also depend on $k$, so the bound
does not guarantee monotone improvement with rank for the trained
adapter. The ablation in Section~\ref{sec:eval:ablation}, which
measures benchmark accuracy rather than cross-entropy, shows
nonmonotone rank effects. Second, the criterion concerns the spectrum
of the constructed correction $C_D$, not the rank of an adapter
that training has produced.

\paragraph{From the constructed adapter to the trained one.}
Theorem~\ref{thm:theory:improvement} concerns the hand-constructed
adapter $E_\eta$, which we call the \emph{comparator}. We now pass
to the adapter that training produces, comparing the two through
the empirical risk.

\begin{proposition}[From the comparator to the trained adapter]
\label{prop:app:trained}
Let $\widehat{\mathcal R}_D$ be the empirical cross-entropy on the
training sample, and let $\mathcal F_{D,k}\subseteq\mathcal E_{D,k}$
be a class of rank-$k$ configurations containing both the
comparator $E_\eta$, for some admissible $\eta$ as in
Theorem~\ref{thm:theory:improvement}, and the trained adapter
$\widehat E_D$. Suppose that
\begin{equation}
\begin{split}
 \widehat{\mathcal R}_D(\widehat E_D)
 &\le\inf_{E\in\mathcal F_{D,k}}\widehat{\mathcal R}_D(E)
       +\varepsilon_{\mathrm{opt},D},\\
 \sup_{E\in\mathcal F_{D,k}}
 \bigl|\mathcal R_D(E)-\widehat{\mathcal R}_D(E)\bigr|&\le\gamma_D .
\end{split}
 \label{eq:app:optimization_generalization}
\end{equation}
Then
$\mathcal R_D(\widehat E_D)\le\mathcal R_D(E_\eta)
+\varepsilon_{\mathrm{opt},D}+2\gamma_D$, and therefore,
by~\eqref{eq:app:comparator_improvement},
\begin{equation}
 \mathcal R_D(\widehat E_D)-\mathcal R_D(0)
 \le-b_{D,k}(\eta)+\varepsilon_{\mathrm{opt},D}+2\gamma_D,
 \label{eq:app:trained_improvement}
\end{equation}
which is~\eqref{eq:theory:trained}. The trained adapter strictly
improves on the frozen backbone whenever
$b_{D,k}(\eta)>\varepsilon_{\mathrm{opt},D}+2\gamma_D$.
\end{proposition}
\begin{proof}
The three inequalities below are, in order, the uniform deviation
bound at $\widehat E_D$, the near-optimality of $\widehat E_D$
together with $E_\eta\in\mathcal F_{D,k}$, and the uniform deviation
bound at $E_\eta$:
\begin{equation*}
\begin{split}
 \mathcal R_D(\widehat E_D)
 &\le\widehat{\mathcal R}_D(\widehat E_D)+\gamma_D\\
 &\le\widehat{\mathcal R}_D(E_\eta)+\varepsilon_{\mathrm{opt},D}+\gamma_D\\
 &\le\mathcal R_D(E_\eta)+\varepsilon_{\mathrm{opt},D}+2\gamma_D .
\end{split}
\end{equation*}
Combining with~\eqref{eq:app:comparator_improvement}
gives~\eqref{eq:app:trained_improvement}.
\end{proof}

The first condition in~\eqref{eq:app:optimization_generalization}
describes the outcome of the training run; we do not bound
$\varepsilon_{\mathrm{opt},D}$.
For HRM-Text, call-specific adapters are restricted to calls within the backward horizon, while shared adapters are applied at every call to the corresponding stack (Section~\ref{sec:eval:experimental_setup}).
Given $\mathcal S_D$, the effect of truncated backpropagation on optimization is absorbed by $\varepsilon_{\mathrm{opt},D}$.
The empirical objective is the CPT or SFT cross-entropy itself, with no term involving the reference execution.

\subsection{A Finite-Sample Bound on the Generalization Gap}
\label{app:theory:generalization}

This subsection bounds $\gamma_D$ in
Proposition~\ref{prop:app:trained} for an idealized model of the way
the adapters are trained: independent and identically distributed
training sequences, with the loss averaged over all supervised
tokens of the sample.

\paragraph{The parameter class.}
A rank-$k$ adapter configuration is specified by its factors
$(A_s,B_s)_{s\in\mathcal S_D}$. We list all entries of all these
matrices in a single vector $\phi\in\mathbb R^{d_\phi}$, where
\begin{equation*}
 d_\phi=\sum_{s\in\mathcal S_D}k\,(d_s^{\mathrm{in}}+d_s^{\mathrm{out}})
\end{equation*}
is the number of trainable adapter parameters ($\phi$ lists the
entries of the configuration $\Phi_D$ of
Section~\ref{sec:design:adaptation}), and write
$E(\phi)\in\mathcal E_{D,k}$ for the corresponding effective
matrices~\eqref{eq:app:lora_branch}. Fix, before the training sample
is drawn, a nonempty set
$\Omega\subseteq\{\phi\in\mathbb R^{d_\phi}:\|\phi\|_2\le R_\phi\}$;
no closedness or convexity is required. The class of
Proposition~\ref{prop:app:trained} is
$\mathcal F_{D,k}=\{E(\phi):\phi\in\Omega\}$, so $\Omega$ must
contain the factors of the comparator $E_\eta$ (for instance those
in~\eqref{eq:app:factors}, whose squared norm is the sum
of~\eqref{eq:app:factor_size} over sites) and the factors of the
trained adapter. The latter must hold for every realization of the
sample, for instance because training constrains or clips the
factor norms to $R_\phi$, or because $R_\phi$ is chosen at least as
large as any factor norm the optimizer can produce.  
  If it holds only on an
event of probability $1-\zeta'$, the failure probability in
Lemma~\ref{lem:app:generalization} becomes $\zeta+\zeta'$. We write
$\mathcal R_D(\phi)$ and $\widehat{\mathcal R}_D(\phi)$ for
$\mathcal R_D(E(\phi))$ and $\widehat{\mathcal R}_D(E(\phi))$.

\paragraph{Sequences, supervised tokens, and the two risks.}
A training example is a token sequence $Z=(x_1,\ldots,x_{|Z|})$;
write $x_{<t}=(x_1,\ldots,x_{t-1})$ for the context at position $t$.
Its supervised positions form the set $\mathcal I(Z)$ (all text
tokens for standard CPT, the suffix tokens under HRM-Text's PrefixLM
objective, and assistant response tokens for SFT), of size
$w(Z)=|\mathcal I(Z)|$, and we assume $1\le w(Z)\le w_{\max}$. For
$t\in\mathcal I(Z)$, let
$\ell_{D,t}(\phi;Z)=\ell_{\mathrm{CE}}\bigl(WH_D(E(\phi))(x_{<t})+b,x_t\bigr)$
be the cross-entropy of the depth-$D$ model with adapter $E(\phi)$
at position $t$, and let
$S_\phi(Z)=\sum_{t\in\mathcal I(Z)}\ell_{D,t}(\phi;Z)$ be the sequence
loss. We assume that each token loss lies in $[0,\ell_{\max}]$ and
is $K_{\mathrm{loss}}$-Lipschitz in $\phi$ on $\Omega$, uniformly in
$Z$ and $t$. For instance, if all logits are bounded by $z_{\max}$
in absolute value on $\Omega$, then $\ell_{\max}=\log V+2z_{\max}$
works. These are additional pointwise assumptions, used only in this
subsection.

Let $Z_1,\ldots,Z_n$ be independent sequences with a common
distribution, and let $\overline w=n^{-1}\sum_iw(Z_i)$. Training
minimizes the token-averaged loss, so the empirical risk and its
population counterpart are the ratios
\begin{equation}
 \widehat{\mathcal R}_D(\phi)
 =\frac{\sum_{i=1}^nS_\phi(Z_i)}{n\,\overline w},
 \qquad
 \mathcal R_D(\phi)=\frac{\mathbb E\,S_\phi(Z)}{\mathbb E\,w(Z)} .
 \label{eq:app:ratio_risk}
\end{equation}
In the notation of Section~\ref{sec:design:adaptation},
$\widehat{\mathcal R}_D(\phi)$ is the training objective
$\mathcal L_D(\Phi_D)$ with $N=n\overline w$ supervised tokens. The
population risk is the expected loss of a supervised token drawn
uniformly from the whole corpus, so that a sequence contributes in
proportion to its number $w(Z)$ of supervised tokens; equivalently,
it is the expectation under the token-weighted supervision
distribution, which assigns to a set $\mathcal A$ of context--token
pairs the probability
\begin{equation}
 \mathcal P(\mathcal A)=
 \frac{\mathbb E\sum_{t\in\mathcal I(Z)}
       \mathbf 1\{(x_{<t},x_t)\in\mathcal A\}}{\mathbb E\,w(Z)} .
 \label{eq:app:token_distribution}
\end{equation}
This is the distribution $\mathcal P$ used throughout
Section~\ref{sec:theory}, because
$\mathcal R_D(\phi)=\mathbb E_{(x,y)\sim\mathcal P}\,
\ell_{\mathrm{CE}}(WH_D(E(\phi))(x)+b,y)$. Tokens within a sequence
may be arbitrarily dependent; only the sequences are assumed
independent.

\begin{lemma}[Uniform deviation for token-averaged supervision]
\label{lem:app:generalization}
For any $a>0$ and $\zeta\in(0,1)$, with probability at least
$1-\zeta$ over the sample, the second condition
in~\eqref{eq:app:optimization_generalization} holds on $\Omega$ with
\begin{equation}
\begin{split}
 \gamma_D&=2K_{\mathrm{loss}}\,a+\frac{2\ell_{\max}w_{\max}}{\overline w}\,t_n,\\
 t_n&=\sqrt{\frac{d_\phi\log(1+2R_\phi/a)+\log(4/\zeta)}{2n}} .
\end{split}
 \label{eq:app:explicit_generalization}
\end{equation}
Since $\overline w\ge1$, it then also holds with the
sample-independent value
$\gamma_D=2K_{\mathrm{loss}}\,a+2\ell_{\max}w_{\max}t_n$.
\end{lemma}

\begin{proof}
\emph{Step 1: a finite net.} Call a subset of $\Omega$
$a$-separated if its points are pairwise more than $a$ apart. The
open balls of radius $a/2$ around the points of an $a$-separated set
are disjoint and contained in the ball of radius $R_\phi+a/2$ about
the origin, so comparing volumes shows that any $a$-separated set has
at most
\begin{equation*}
 \Bigl(\frac{R_\phi+a/2}{a/2}\Bigr)^{d_\phi}=(1+2R_\phi/a)^{d_\phi}
\end{equation*}
points. Let $\Psi\subseteq\Omega$ be an $a$-separated subset of
maximal cardinality, fixed before the sample is drawn. Then
$|\Psi|\le(1+2R_\phi/a)^{d_\phi}$ by the volume bound, $|\Psi|\ge1$
because $\Omega$ is nonempty, and every $\phi\in\Omega$ is within
distance $a$ of some $\psi\in\Psi$, because otherwise $\phi$ could
be added to $\Psi$.

\emph{Step 2: concentration at the net points.} For each
$\psi\in\Psi$, the variables $S_\psi(Z_1),\ldots,S_\psi(Z_n)$ are
independent with values in $[0,\ell_{\max}w_{\max}]$, and
$w(Z_1),\ldots,w(Z_n)$ are independent with values in
$[1,w_{\max}]$. Writing $\overline S_\psi=n^{-1}\sum_iS_\psi(Z_i)$,
Hoeffding's inequality gives, for every $\epsilon>0$,
\begin{equation*}
\begin{split}
 \mathbb P\bigl(|\overline S_\psi-\mathbb E\,S_\psi(Z)|
   >\ell_{\max}w_{\max}\epsilon\bigr)
 &\le2\exp(-2n\epsilon^2),\\
 \mathbb P\bigl(|\overline w-\mathbb E\,w(Z)|>w_{\max}\epsilon\bigr)
 &\le2\exp(-2n\epsilon^2).
\end{split}
\end{equation*}
Take $\epsilon=t_n$ and apply a union bound over these $|\Psi|+1$
events. By the choice of $t_n$,
$\exp(-2nt_n^2)=(1+2R_\phi/a)^{-d_\phi}\,\zeta/4\le\zeta/(4|\Psi|)$,
so the probability that any of them fails is at most
$2(|\Psi|+1)\zeta/(4|\Psi|)\le\zeta$. On the complementary event
$\mathcal G$,
\begin{equation}
\begin{split}
 |\overline S_\psi-\mathbb E\,S_\psi(Z)|&\le\ell_{\max}w_{\max}t_n
 \quad\text{for all }\psi\in\Psi,\\
 |\overline w-\mathbb E\,w(Z)|&\le w_{\max}t_n .
\end{split}
 \label{eq:app:concentration}
\end{equation}

\emph{Step 3: from sums to ratios.} On $\mathcal G$, for each
$\psi\in\Psi$, abbreviating $\mathbb E\,S_\psi=\mathbb E\,S_\psi(Z)$
and $\mathbb E\,w=\mathbb E\,w(Z)$,
\begin{equation*}
\begin{split}
 \widehat{\mathcal R}_D(\psi)-\mathcal R_D(\psi)
 &=\frac{\overline S_\psi}{\overline w}
  -\frac{\mathbb E\,S_\psi}{\mathbb E\,w}\\
 &=\frac{\overline S_\psi-\mathbb E\,S_\psi}{\overline w}
  -\frac{\mathbb E\,S_\psi}{\mathbb E\,w}\cdot
   \frac{\overline w-\mathbb E\,w}{\overline w}\\
 &=\frac{\overline S_\psi-\mathbb E\,S_\psi}{\overline w}
  -\frac{\mathcal R_D(\psi)}{\overline w}
   \bigl(\overline w-\mathbb E\,w\bigr).
\end{split}
\end{equation*}
Because $\mathcal R_D(\psi)$ is an average of token losses in
$[0,\ell_{\max}]$ and $\overline w>0$, the
bounds~\eqref{eq:app:concentration} give
$\bigl|\widehat{\mathcal R}_D(\psi)-\mathcal R_D(\psi)\bigr|
\le2\ell_{\max}w_{\max}t_n/\overline w$.

\emph{Step 4: from the net to the whole class.} Both risks are
$K_{\mathrm{loss}}$-Lipschitz in $\phi$: each is a weighted average
of token losses with nonnegative weights summing to one (the weight
$1/(n\overline w)$ for every supervised token in the empirical risk,
and the token-count weighting~\eqref{eq:app:token_distribution} for
the population risk), and each token loss is
$K_{\mathrm{loss}}$-Lipschitz. Given $\phi\in\Omega$, pick
$\psi\in\Psi$ with $\|\phi-\psi\|_2\le a$. Then, on $\mathcal G$,
\begin{equation*}
\begin{split}
 &\bigl|\mathcal R_D(\phi)-\widehat{\mathcal R}_D(\phi)\bigr|\\
 &\quad\le\bigl|\mathcal R_D(\phi)-\mathcal R_D(\psi)\bigr|
  +\bigl|\mathcal R_D(\psi)-\widehat{\mathcal R}_D(\psi)\bigr|\\
 &\qquad+\bigl|\widehat{\mathcal R}_D(\psi)-\widehat{\mathcal R}_D(\phi)\bigr|\\
 &\quad\le K_{\mathrm{loss}}a+\frac{2\ell_{\max}w_{\max}}{\overline w}t_n
  +K_{\mathrm{loss}}a,
\end{split}
\end{equation*}
which is~\eqref{eq:app:explicit_generalization}.
\end{proof}

Four remarks on the bound. It counts independent sequences rather
than independent tokens, so it applies to packed training sequences.
It holds uniformly over the fixed class $\Omega$, so it applies to
the trained adapter even though the trained adapter depends on the
sample; the value $\gamma_D$
in~\eqref{eq:app:explicit_generalization} depends on the sample
through $\overline w$, and Proposition~\ref{prop:app:trained} may be
applied on the event of the lemma with this value or with the
sample-independent one. For the runs of Section~\ref{sec:eval}, the
number of independent 32K-token sequences is on the order of
$3\times10^4$ (one billion tokens), while $d_\phi$ is in the millions
or more, so $t_n>1$ and the bound exceeds the loss scale; like
uniform-convergence bounds for neural networks generally,
Lemma~\ref{lem:app:generalization} identifies how $\gamma_D$ depends
on the class, the sequence count, and the token weighting, but does
not certify a small gap for these runs. Finally, if one is only
interested in the loss on the training corpus itself, so that
$\mathcal P$ is taken to be the empirical token distribution of that
corpus, then $\mathcal R_D=\widehat{\mathcal R}_D$ on $\Omega$, the
second condition in~\eqref{eq:app:optimization_generalization}
holds with $\gamma_D=0$, and the lemma is not needed.

\subsection{Scope of the Results}
\label{app:theory:scope}

\emph{Sufficient, not necessary.} The theorems describe one
mechanism by which a depth-specific adapter can lower the
fixed-depth loss: first-order compensation of omitted computation.
Cross-entropy training may lower the loss in other ways, including
by moving the hidden states farther from the reference execution.
At $D=T$, both $\Delta_D$ and $\Gamma_D$ vanish and the mechanism
offers no strict gain.

\emph{Local and existential.} The theorems concern a single adapter
configuration $E_\eta\in\mathcal B_\rho$ with a small step $\eta$
and compare it with the frozen backbone at the same depth, not with
the reference execution; the guaranteed gain
$\max_\eta b_{D,k}(\eta)\le\mu_{D,k}^2/(2\beta_D\|C_{D,k}\|^2)$ can be
far smaller than $\Gamma_D$. The constants $K_D$,
$\|J_D\|_{\mathrm{op}}$, $\|C_D\|$, and $\|q_D\|_{\mathcal H}$ are not
estimated, and $C_D$ solves a least-squares problem in a space of
dimension $\sum_sd_s^{\mathrm{in}}d_s^{\mathrm{out}}$, so the
construction is existential rather than computational. A trained
adapter need not lie in $\mathcal B_\rho$; it is related to $E_\eta$
only through~\eqref{eq:theory:trained}.

\emph{Choice of the reference depth.} $T$ is any deeper
configuration with $\Gamma_D>0$ and may be chosen to maximize
$\Gamma_D$; if no deeper execution of the frozen backbone has lower
loss than depth $D$ on $\mathcal P$, the mechanism offers no gain.

\emph{One depth at a time.} The analysis is applied separately to
each supported depth, which is also how the adapters are trained.
If Lemma~\ref{lem:app:generalization} is invoked for all depths in
$\mathcal D$ simultaneously, a union bound with failure probability
$\zeta/|\mathcal D|$ for each depth gives a simultaneous guarantee
(each $t_n$ then contains $\log(4|\mathcal D|/\zeta)$ in place of
$\log(4/\zeta)$). The comparison is between a depth-specific
adapter and the frozen backbone at the same depth. A single adapter
trained for all depths is a different design and is outside this
analysis.

\emph{What is measured.} The guarantees concern expected
cross-entropy on supervised contexts, at a fixed depth, under the
training distribution. Generated-answer accuracy on downstream
benchmarks and behavior under distribution shift lie outside them
and are assessed empirically in Section~\ref{sec:eval}.


\emph{Relation to the experiments.}
Section~\ref{sec:eval} evaluates model quality and serving performance.
Section~\ref{sec:eval:empirical_support} provides empirical evidence of loss-reducing compensation, but do not certify the theorem's quantitative loss bound or the optimization and generalization terms in Eq.~\eqref{eq:theory:trained}.
\section{Additional Evaluation Details and Results}
\label{app:eval}

\subsection{Additional experimental setup}

\paragraph{Training setups.}
We construct the training corpora based on the original data recipes of HRM-Text and Ouro.
For general instruction-following and question-answering, we incorporate data from FLAN~\cite{flan}, OpenBookQA~\cite{openbookqa}, the text-only subset of ScienceQA~\cite{scienceqa}, No Robots~\cite{no_robots}, and SYNTH~\cite{synth}.
For mathematics and science problem-solving, we incorporate data from the DeepMind Mathematics dataset~\cite{dm_math}, the training splits of MATH and AMPS (Mathematica and Khan Academy)~\cite{math}, the training split of GSM8K~\cite{gsm8k}, NuminaMath-1.5~\cite{numina_math}, Omni-MATH~\cite{omnimath}, ARB~\cite{arb}, SciBench~\cite{scibench}, TheoremQA~\cite{theoremqa}, and the Principia Collection~\cite{principia}.
For reasoning, we incorporate data from OpenThoughts2-1M~\cite{openthoughts2} and
AceReason-1.1-SFT~\cite{acereason11}, with the thinking tokens removed.

During continual pretraining in \sys, Ouro uses a causal language-modeling objective, with adapters applied at every stack call and gradients propagated through all calls.
For HRM-Text, the PrefixLM loss is computed only on suffix tokens.
Call-specific adapters are attached only to calls within the backward horizon, while shared adapters are applied at every call to the corresponding stack.
In both cases, HRM-Text propagates gradients only through calls within the backward horizon.
Each training run processes approximately 1B tokens, using packed sequences of 32K tokens and a global batch size of 32 sequences.
HRM-Text uses Adam-atan2 with a cosine schedule from $3 \times 10^{-5}$ to $3 \times 10^{-6}$, and Ouro uses AdamW with a cosine learning-rate schedule from $10^{-4}$ to $10^{-5}$.

\begin{figure}[!t]
    \centering
    \includegraphics[width=\columnwidth]{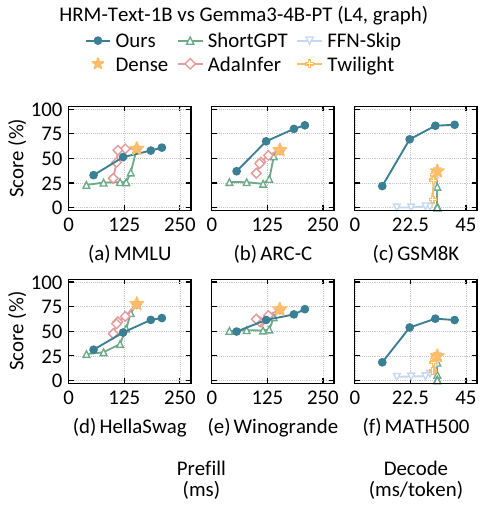}
    \caption{Accuracy--latency trade-offs for HRM-Text-1B (Ours) and Gemma3-4B-PT (baselines) on an NVIDIA L4 GPU with batch size 1.
    Ours uses rank-64 LoRA at depths 1--3 and the unadapted backbone at depth 4.
    Dynamic-baseline points pair eager-mode accuracy with static CUDA-graph latency proxies that exclude decision overheads.}
    \label{fig:eval_accuracy_latency_gemma3_4b_pt_graph}
\end{figure}

\paragraph{Evaluation setups.}
We use the same evaluation datasets and protocols as the original authors of HRM-Text and Ouro.
Generation uses greedy decoding, a context limit of 4,096 tokens, and at most 3,072 generated tokens.
We report accuracy or pass@1 as appropriate, together with the unweighted mean over each model's benchmark suite.

HRM-Text-1B is evaluated on MMLU~\cite{mmlu}, ARC-Challenge~\cite{arc}, HellaSwag~\cite{hellaswag}, Winogrande~\cite{winogrande}, GSM8K~\cite{gsm8k}, and MATH500~\cite{math500, math}.
The four multiple-choice benchmarks use 5, 25, 10, and 5 demonstrations, respectively, while GSM8K and MATH500 use zero-shot prompting.
Ouro-2.6B is evaluated on MMLU, ARC-Challenge, HellaSwag, Winogrande, GSM8K, HumanEval+, and MBPP+.
HumanEval+ and MBPP+ are the EvalPlus~\cite{evalplus} extensions of HumanEval~\cite{humaneval} and MBPP~\cite{mbpp}.
All benchmarks are used for evaluation only, without modification.
Multiple-choice tasks use likelihood-based scoring with the same few-shot counts.
GSM8K uses three-shot chain-of-thought prompting, while HumanEval+ and MBPP+ use zero-shot prompting.

\subsection{Additional empirical results}

Figure~\ref{fig:eval_accuracy_latency_gemma3_4b_pt_graph} extends the algorithmic comparison to Gemma3-4B-PT, following the latency measurement protocol in Section~\ref{sec:eval:algorithmic_approaches}.
At a skipping ratio of 0.25, FFN-SkipLLM reduces its decode-latency proxy by 14\%, but retains only 3\% and 17\% of the dense model's GSM8K and MATH500 scores, respectively.
Twilight at $p=0.95$ preserves more accuracy but reduces its latency proxy by only 4\%.
At depth 2, \sys reduces decode latency by 45\% while retaining 82\% and 88\% of its unadapted depth-4 scores on these tasks.

\end{document}